\documentclass[lettersize,journal]{IEEEtran}
\usepackage{amsmath,amsfonts}
\usepackage{algorithmic}
\usepackage{algorithm}
\usepackage{array}
\usepackage{xcolor}
\usepackage[caption=false,font=normalsize,labelfont=sf,textfont=sf]{subfig}
\usepackage{textcomp}
\usepackage{stfloats}
\usepackage{url}
\usepackage{verbatim}
\usepackage{graphicx}
\usepackage{cite}
\usepackage{multirow}
\usepackage{makecell}
\usepackage{enumitem}
\usepackage{booktabs}  
\newcommand\ourspace{Generalized Radon Space}
\newcommand\ourspaceab{GRS}
\definecolor{revisionblue}{RGB}{0, 0, 255}

\begin{document}

\title{Generalized Radon Space: Unified Projection Representation Across CT Geometries}

\author{Hui Lin,
        Qi Xie,
        Hong Wang,
        Dong Zeng,
        Kai Ye,
        Jianhua Ma,
        Deyu Meng
}

\markboth{}{}

\maketitle

\begin{abstract}
Computed tomography (CT) employs diverse acquisition geometries, resulting in projection data with fundamentally different sampling patterns and structural characteristics. Such geometry-dependent representations make it difficult to directly transfer projection information across CT systems and pose a particular challenge to learning-based reconstruction models, which are often tightly coupled to the discrete structure of a specific sinogram. Although classical CT theory provides a common parameterization for X-ray line integrals, conventional geometry conversion mainly exploits it through discrete rebinning, where projection samples are interpolated from one prescribed acquisition grid to another. In this work, we propose the \ourspace{} (\ourspaceab{}), a unified continuous representation for two-dimensional CT projection measurements. Built upon the common X-ray line parameterization of the Radon transform, \ourspaceab{} represents the complete object-dependent ray-integral field while preserving the intrinsic geometric relationships among rays, such that lines with similar orientations and spatial offsets remain neighboring samples in the representation. Parallel-beam, fan-beam, and static CT measurements can therefore be interpreted as different sampling trajectories over the same continuous projection field, decoupling the underlying projection representation from the physical acquisition geometry. This formulation provides a favorable domain for continuous projection modeling. By learning the underlying ray-integral field with an implicit neural representation, unmeasured projections can be estimated at arbitrary ray coordinates, enabling both intra-geometry projection completion and direct cross-geometry projection synthesis. Measurements of the same object acquired under multiple geometries can further be jointly incorporated as complementary observations of the same field. Once learned, the continuous representation can be queried along a different target sampling trajectory, enabling unified cross-geometry learning without requiring target-geometry measurements, paired cross-geometry supervision, or target-specific retraining. Consequently, when a new acquisition geometry is introduced, its projections can be synthesized by querying the corresponding sampling trajectory in the \ourspaceab{} and then processed using existing downstream reconstruction algorithms, without designing a geometry-specific reconstruction method. Extensive experiments on simulated and real measured CT data demonstrate that the proposed \ourspaceab{} provides a more favorable representation for continuous projection modeling than conventional sinogram coordinates, improves reconstruction across different sampling conditions, and enables robust projection synthesis among heterogeneous acquisition geometries. 
\end{abstract}


\section{Introduction}\label{sec:introduction}
\IEEEPARstart{C}{omputed} tomography (CT) employs diverse acquisition geometries, including classical parallel-beam and fan-beam configurations as well as emerging static CT. Such geometric diversity allows CT systems to accommodate different imaging requirements, but also gives rise to substantially different coordinate systems, sampling trajectories, and data organizations. Consequently, measurements of physically equivalent X-ray paths may be recorded at different coordinates in their geometry-specific acquisition coordinate systems, making it difficult to directly transfer or reuse projection measurements across different acquisition geometries.

\begin{figure*}[t]
  \begin{center}
  \includegraphics[width = 0.95\linewidth]{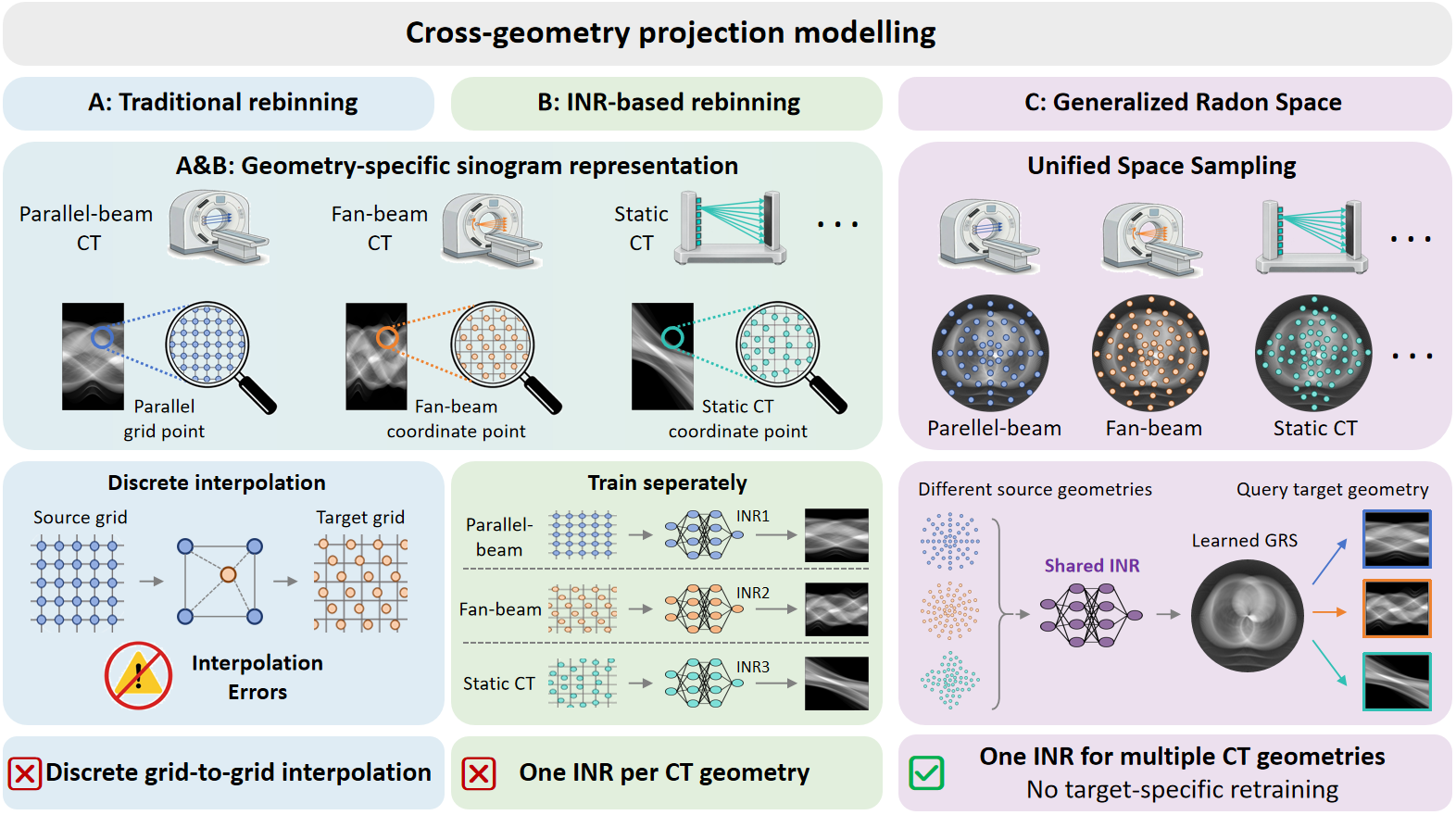}
   \caption{Conceptual comparison of three strategies for cross-geometry CT projection modeling. (A) Traditional rebinning converts measurements between discrete acquisition grids through interpolation, which may introduce errors into the synthesized projections. (B) Geometry-specific projection-domain INRs model continuous sinograms in their respective acquisition coordinates, requiring separate training for different geometries. (C) The proposed Generalized Radon Space (GRS) represents parallel-beam, fan-beam, and static CT measurements of the same object as different sampling patterns over a shared continuous ray-integral field. An INR learns this field from measurements acquired under one or more source geometries and synthesizes target-geometry projections by querying the corresponding ray coordinates, without target-specific retraining.}
   \label{fig:transformation}
   \end{center}
\end{figure*}

A conventional approach to transferring projection data between acquisition geometries is rebinning~\cite{kachelriess2000advanced,defrise2001rebinning}, as illustrated in the left panel of Fig.~\ref{fig:transformation}. Since projection measurements are available only at discrete ray locations, rebinning generally relies on interpolation to estimate the projection values required by the target grid. Its performance therefore depends on the density and geometric distribution of the acquired samples, and the resulting interpolation errors may affect subsequent image reconstruction. Moreover, rebinning uses the common X-ray line parameterization primarily to convert one discrete projection grid into another, rather than to construct a continuous field that can be learned jointly from heterogeneous measurements.

Learning-based CT reconstruction has been explored through several representative paradigms, including projection-domain preprocessing~\cite{lee2017view,dong2019sinogram,tan2019sharpness}, image-domain postprocessing~\cite{chen2017low,shan2019competitive,huang2021learning}, dual-domain learning~\cite{shen2019patient,he2020radon,zhang2022dream}, and model-based unrolled networks~\cite{adler2018learned,chen2020airnet,wang2019admmbased}. Despite their different architectures, most of these methods operate on discretized sinograms or images associated with a specific acquisition geometry. Consequently, the learned mapping is often coupled to the corresponding coordinate system, sampling pattern, and forward model. Parameter-conditioned approaches partially alleviate this limitation by incorporating acquisition parameters into the network, allowing a single model to accommodate several predefined imaging configurations~\cite{xia2021ct,chen2023dual}. However, the geometries to be supported generally need to be included during training, which limits the application of these models to previously unseen acquisition configurations.

Recently, Implicit Neural Representations (INRs)~\cite{mildenhall2021nerf,sitzmann2020implicit,tancik2020fourier} have emerged as a powerful paradigm for continuous CT modeling. While early INR approaches primarily parameterized the reconstructed volume in the image domain (e.g., SCOPE~\cite{wu2023self}, Spener~\cite{tian2025unsupervised}), projection-domain INRs (e.g., CoIL~\cite{sun2021coil}) have demonstrated a more flexible and decoupled alternative. By directly modeling the continuous projection data, these methods can estimate unmeasured rays at arbitrary sampling densities, allowing the synthesized projections to be seamlessly processed by any off-the-shelf downstream reconstruction algorithm~\cite{shi2025ring}. 

However, as illustrated in the middle panel of Fig.~\ref{fig:transformation}, existing projection-domain INRs still rely on geometry-specific sinogram coordinates. Although such coordinates are effective for representing individual acquisition systems, their physical meanings and local neighborhood structures are inherently coupled with the underlying scanning geometry. Consequently, local neighborhoods defined in one sinogram coordinate system may not preserve the underlying geometric relationships among X-ray rays across different acquisition configurations. A continuous projection function learned in one geometry-specific coordinate system therefore cannot be directly queried according to the sampling trajectory of another geometry, limiting the transferability of projection-domain INRs across heterogeneous CT systems.

Fundamentally, both conventional rebinning and projection-domain INRs share a broader limitation: a strict reliance on geometry-specific sinogram representations, as conceptually illustrated in Fig.~\ref{fig:transformation} (A\&B). While rebinning attempts to bridge diverse geometries through discrete interpolation, it mainly performs coordinate conversion between predefined sampling grids without constructing a continuous projection field. INRs, on the other hand, achieve continuous modeling but remain constrained by the aforementioned geometry-coupled coordinate systems. Consequently, a key missing component in current approaches is not a common mathematical parameterization of X-ray line integrals, but rather a unified representation that fully leverages this parameterization as a shared and continuous domain across all acquisition geometries.

Classical CT theory provides the theoretical foundation for constructing such a unified domain. Fundamentally, every two-dimensional CT measurement is an X-ray line integral, uniquely parameterized by its orientation $\theta$ and signed distance $s$ from the origin. A specific acquisition geometry only determines which X-ray lines are measured and how they are sampled, while it does not alter the underlying object-dependent continuous field of line integrals. From this perspective, parallel-beam, fan-beam, and static CT measurements can be intuitively reinterpreted as different sampling trajectories operating over the exact same continuous ray domain. This critical observation motivates a paradigm shift for cross-geometry projection modeling: can we learn a shared continuous ray-integral field from heterogeneous measurements, and subsequently query it along an arbitrary target trajectory to directly synthesize the required projections?

\begin{figure*}[t]
  \begin{center}
  \includegraphics[width = 0.9\linewidth]{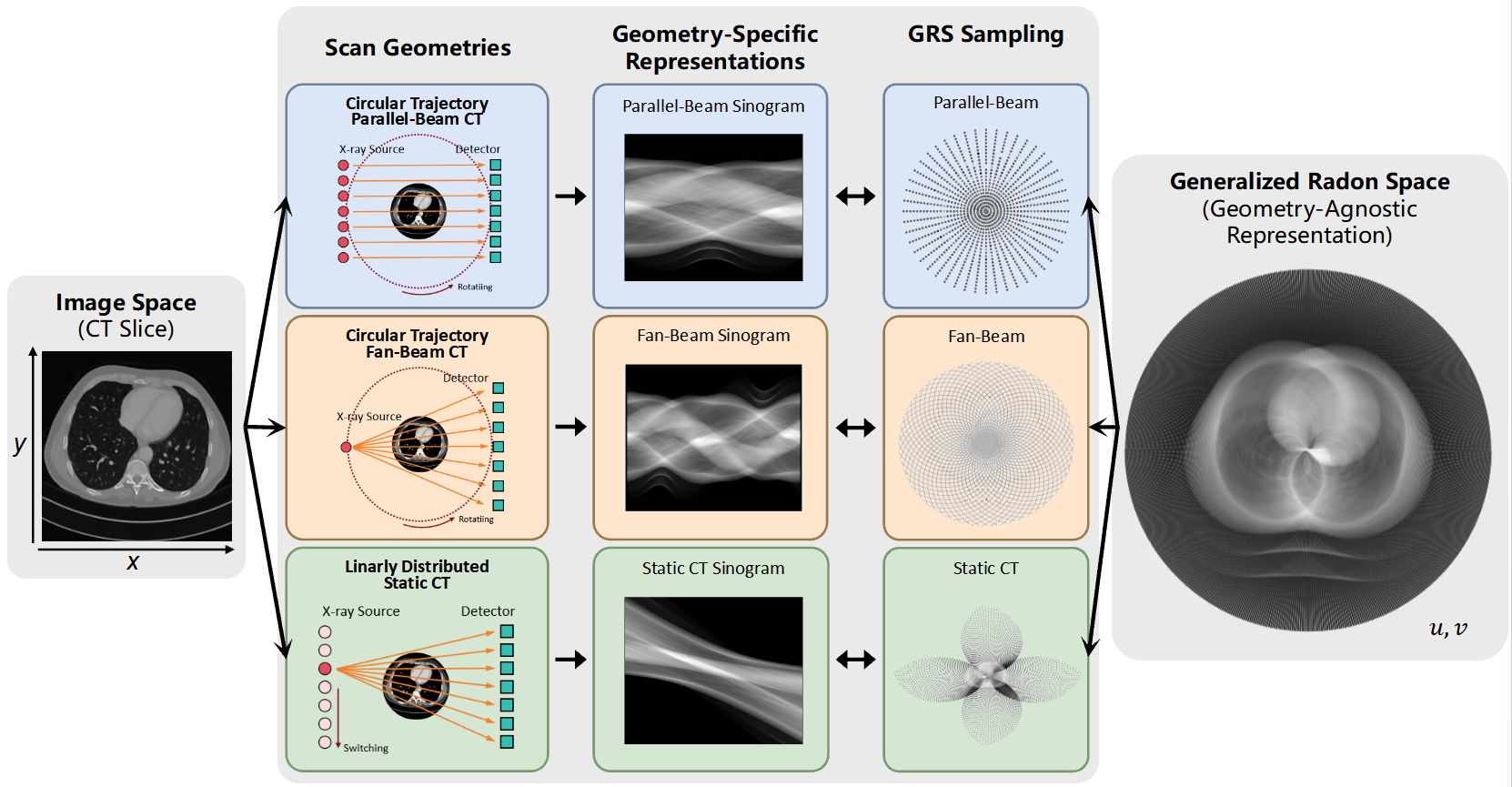}
   \caption{Overview of the proposed \ourspace{}. The continuous ray-integral field associated with an object is represented in a shared Cartesian ray domain. In this physically meaningful domain, different acquisition geometries, such as Parallel-Beam (blue), Fan-Beam (orange), and Static CT (green), are interpreted merely as different discrete sampling patterns of a unified continuous space, rather than separate, geometry-specific sinogram data structures.}
   \label{fig:overview}
   \end{center}
   \vspace{-2mm}
\end{figure*}

Motivated by this perspective, we introduce the \ourspace{} (\ourspaceab{}), a unified continuous representation of two-dimensional CT projection data. The proposed space is constructed to represent the complete family of X-ray line integrals associated with an object, where each coordinate identifies a unique X-ray line and the corresponding function value gives the integral of the object along that ray. Beyond providing a common representation, the \ourspaceab{} characterizes X-ray paths by their intrinsic orientations and spatial offsets, ensuring that geometrically related rays remain close in the representation. Parallel-beam, fan-beam, and static CT measurements can therefore be interpreted as different sampling patterns over the same object-dependent continuous ray-integral field. Under this formulation, the acquisition geometry determines where the field is sampled, while the physical meaning and local organization of the ray representation remain consistent across geometries. This concept is illustrated in the right panel of Fig.~\ref{fig:transformation}. And Fig.~\ref{fig:overview} further illustrates how different
acquisition geometries sample the same object-dependent
continuous ray-integral field.

To make this shared representation suitable for continuous neural modeling, the \ourspaceab{} further incorporates a topology-regularized embedding. This design avoids the collapse of central rays caused by direct polar mapping and regularizes the resulting central region through directionally consistent structural filling. The completed space provides a denser, smoother, and more regular organization of the projection field, in which X-ray paths with similar orientations and spatial offsets remain close to one another. Such local continuity is well suited to the smooth inductive bias of INRs and facilitates the estimation of projection values from finite and irregularly distributed measurements.

Beyond projection completion, the shared representation naturally supports cross-geometry modeling. Measurements acquired under one geometry can be used to recover the common projection field and subsequently synthesize projections along the sampling pattern of another geometry. When measurements of the same object are available from multiple geometries, they can also be jointly used as complementary observations of the same field. In this way, different acquisition configurations are handled within a common representation, enabling intra-geometry projection completion, multi-geometry joint learning, and inter-geometry projection synthesis within a unified framework. Since the synthesized projections can be directly processed by existing reconstruction algorithms, a new acquisition geometry can be accommodated by specifying and querying its sampling trajectory, reducing the need to develop a geometry-specific reconstruction method.

Overall, we make the following four contributions:

\begin{enumerate}

\item We reformulate heterogeneous CT projection modeling from discrete geometry-to-geometry conversion into continuous field representation over a common ray domain. Specifically, we introduce the \ourspace{}, which represents the complete family of two-dimensional X-ray line integrals while preserving their intrinsic geometric topology. Under this formulation, parallel-beam, fan-beam, and irregular static CT measurements are no longer treated as separate sinogram structures, but as geometry-specific observations of the same object-dependent ray-integral field.

\item We develop a continuous projection learning framework over the \ourspaceab{} that directly models the underlying ray-integral field from finite measurements. By organizing samples according to their physical ray coordinates, the framework exploits correlations among geometrically neighboring rays and supports prediction at arbitrary unsampled locations. Measurements of the same object acquired under different geometries can also be jointly incorporated as complementary observations of a single continuous field.

\item We enable direct cross-geometry generalization from raw projection measurements through continuous querying. Once the ray-integral field is learned from a source geometry, projections under a different target geometry can be synthesized simply by querying the same representation along the target sampling pattern, without target-geometry measurements, paired cross-geometry supervision, or target-specific retraining. To the best of our knowledge, this is the first learning-based CT framework to achieve direct cross-geometry generalization directly from projection measurements.

\item We extensively validate the proposed framework on both simulated and real measured CT data involving parallel-beam, fan-beam, and irregular static geometries. The results demonstrate its effectiveness for intra-geometry projection completion, multi-geometry joint modeling, and cross-geometry projection synthesis, consistently yielding high-quality projections and improved reconstruction fidelity across heterogeneous acquisition settings.
\end{enumerate}

The remainder of this paper is organized as follows. Section~\ref{sec:related_work} reviews related studies on CT reconstruction and continuous representation learning. Section~\ref{sec:preliminaries} introduces the necessary preliminaries on the Radon transform and X-ray line parameterization. Section~\ref{sec:methodology} presents the proposed \ourspace{} and the corresponding continuous projection modeling framework. Sections~\ref{sec:setup} and~\ref{sec:results} describe the experimental settings and present the experimental results, respectively. Finally, Section~\ref{sec:conclusion} concludes the paper.

\section{Related Works}\label{sec:related_work}
\subsection{Computed Tomography (CT) Reconstruction}
CT reconstruction is classically rooted in analytical methods, with the Filtered Back-Projection (FBP) algorithm~\cite{hounsfield1973computerized, cormack1963representation} serving as the cornerstone of clinical CT due to its closed-form efficiency and computational speed. However, FBP’s reliance on the idealized Radon transform makes it susceptible to noise and artifacts under low-dose or sparse-view configurations~\cite{szczykutowicz2022review, koetzier2023deep}. To address these ill-posed conditions, extensive efforts have focused on incorporating prior knowledge into the reconstruction process. These priors are typically formulated as regularization terms imposed in either the image or projection domain, such as total variation (TV)~\cite{sidky2008image, ritschl2011improved}, nonlocal self-similarity~\cite{bao2019convolutional}, sparsity constraints~\cite{kim2017low}, and statistical noise models~\cite{xie2017robust}. While these handcrafted priors have proven effective in controlled settings, their performance often degrades in complex, real-world clinical scenarios where the underlying assumptions are violated~\cite{tao2021learning}.

In recent years, the paradigm has shifted toward deep learning-based reconstruction, leveraging the high-capacity modeling of neural networks to learn complex mappings from data. Early data-driven approaches primarily employed Convolutional Neural Networks (CNNs) through three representative paradigms: projection-domain pre-processing~\cite{lee2017view, dong2019sinogram, tan2019sharpness}, image-domain post-processing~\cite{chen2017low, shan2019competitive, huang2021learning}, and dual-domain hybrid learning~\cite{shen2019patient, he2020radon, zhang2022dream}. Furthermore, a more principled advancement emerged with unrolled iterative networks, such as the Learned Primal-Dual (LPD)~\cite{adler2018learned}, AirNet~\cite{chen2020airnet} and ADMM-Net~\cite{wang2019admmbased}, which integrate the physical forward and backward model directly into the network architecture. These hybrid models achieve a superior trade-off between physical consistency and data-driven flexibility.

Despite their success, most existing DL models are tightly coupled to specific acquisition geometries. This geometric dependency necessitates rebinning-based transformations~\cite{kachelriess2000advanced, defrise2001rebinning} for cross-system applications, which frequently introduce interpolation-induced distortions and limit model portability across heterogeneous CT systems.

\subsection{Implicit Neural Representations for CT Reconstruction}

Implicit Neural Representations (INRs) have recently emerged as a powerful paradigm for modeling continuous signals by parameterizing them as coordinate-based neural functions~\cite{mildenhall2021nerf, sitzmann2020implicit, tancik2020fourier}. INRs have demonstrated remarkable success in image generation, super-resolution, and 3D object shape reconstruction~\cite{chabra2020deep, mildenhall2021nerf, zhang2022implicit, mescheder2019occupancy, wu2021irem}. In CT imaging, INRs have been explored to address the ill-posedness of reconstruction from sparse-view or limited-angle data. Recent advances in this field can be broadly categorized into two distinct paradigms: \textit{image-domain} and \textit{projection-domain} representations. 

In the \textit{image domain}, frameworks like SCOPE~\cite{wu2023self} and Spener~\cite{tian2025unsupervised} formulate reconstruction as an iterative physical optimization process. They leverage the INR as a continuous volumetric prior, computing forward projections at every training iteration to enforce data fidelity against the measured sinogram. The paradigm also extends to solving complex physical phenomena, such as integrating polychromatic forward models for unsupervised metal artifact reduction (MAR)~\cite{wu2023unsupervised}, multi-material decomposition~\cite{wu2025jsover}, 4D dynamic scene modeling~\cite{reed2021dynamic}, and Bayesian joint reconstruction~\cite{shi2024implicit}.  However, while these methods achieve high reconstruction quality, they suffer from architectural rigidity. As the neural network is intrinsically optimized toward a static image-space output, the resulting representation lacks modular flexibility and cannot be easily adapted or seamlessly integrated into alternative downstream reconstruction pipelines.

On the other hand, the \textit{projection-domain} paradigm, such as CoIL~\cite{sun2021coil} and the stripe-correction method~\cite{shi2025ring}, treat the INR as a decoupled data-imputation tool. These methods focus on modeling the projection manifold to interpolate unmeasured rays. A key advantage of this paradigm is its architectural versatility: the synthesized projections can be queried at arbitrary densities and seamlessly integrated with a variety of reconstruction algorithms.

However, the efficacy of existing projection-domain methods is fundamentally constrained by the chosen representation space. When defined in conventional sinogram domains, INRs are forced to model projection data that is both non-smooth and intrinsically tied to specific scanner geometries. These irregular sampling patterns and distortions disrupt the smooth inductive bias of neural networks, leading to sub-optimal representation and poor generalization across heterogeneous systems. These challenges underscore the need for a geometry-agnostic representation that provides a unified and structurally regular domain for continuous modeling. This space enables efficient and consistent learning across heterogeneous CT systems while ensuring high quality reconstruction.

\begin{figure*}[t]
  \begin{center}
  \includegraphics[width = 0.8\linewidth]{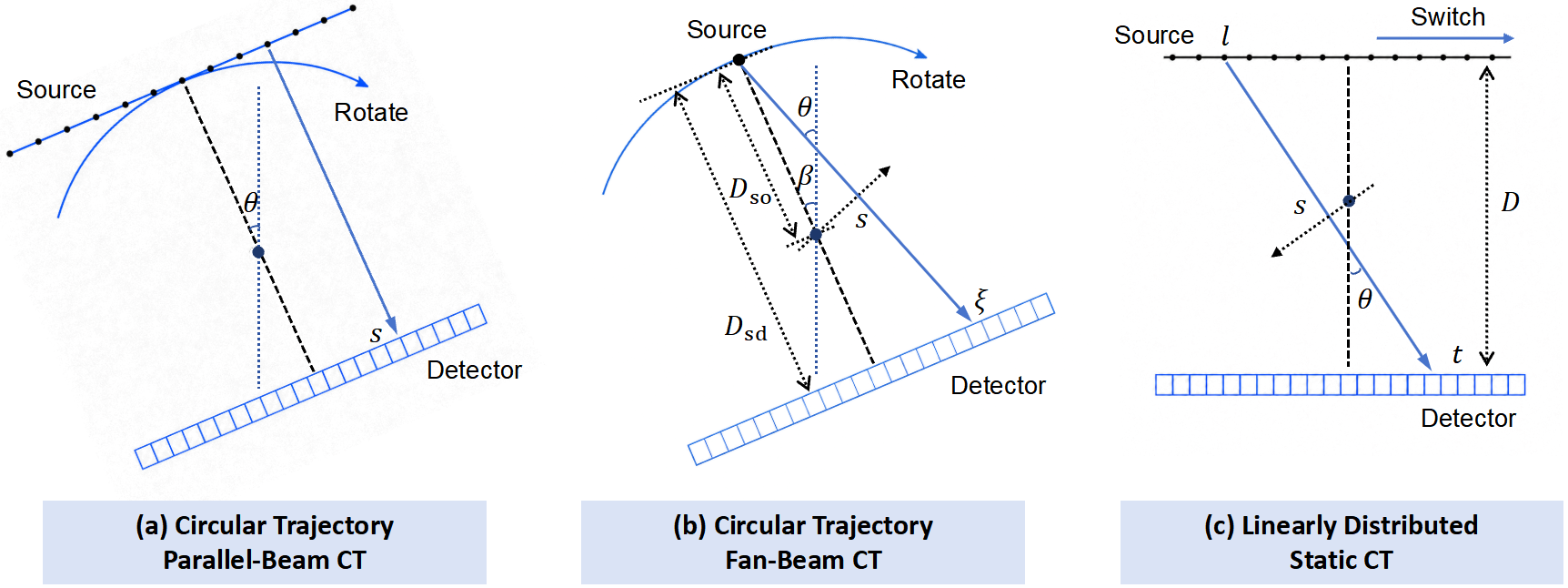}
   \caption{Representative CT acquisition geometries and their underlying X-ray rays. Although parallel-beam, fan-beam, and static CT employ different source--detector configurations and native acquisition coordinates, each measurement corresponds to a line integral along an X-ray path, which can be characterized by its line orientation and signed distance from the object center.}
   \label{fig:geometries}
   \end{center}
\end{figure*}

\section{Preliminaries}\label{sec:preliminaries}

In X-ray CT, each projection measurement records the accumulated attenuation of an object along an X-ray path. As illustrated in Fig.~\ref{fig:geometries}, different CT systems may employ substantially different source--detector configurations, including parallel-beam, fan-beam, and static geometries. Despite these differences, each two-dimensional measurement corresponds to an integral along a straight line and can therefore be described through a common line parameterization.

Let $f(x,y)$ denote a two-dimensional object defined on $\mathbb{R}^2$. Its classical Radon transform is defined as
\begin{equation}
\mathcal{R}f(\theta,s)
=
\int_{\mathbb{R}^2}
f(x,y)\,
\delta\!\left(
x\cos\theta+y\sin\theta-s
\right)
\,\mathrm{d}x\,\mathrm{d}y,
\label{eq:radon_def}
\end{equation}
where $\theta\in[0,\pi)$ specifies the normal direction of the integration line, $s\in\mathbb{R}$ is its signed perpendicular distance from the origin, and $\delta(\cdot)$ denotes the Dirac delta distribution. Each coordinate $(\theta,s)$ therefore uniquely specifies an undirected X-ray line in the two-dimensional object domain.

Importantly, the Radon coordinates $(\theta,s)$ characterize the X-ray line itself rather than a particular scanner configuration. The native acquisition coordinates of a CT system, such as the view and detector coordinates in parallel-beam CT, source angle and detector position in fan-beam CT, or source--detector indices in static CT, determine which subset of these lines is measured. Different acquisition geometries can therefore be regarded as different sampling patterns over the same underlying family of X-ray lines.

\section{Methodology}\label{sec:methodology}

Building upon the common X-ray line parameterization introduced in Sec.~\ref{sec:preliminaries}, we develop the \ourspace{} (\ourspaceab{}) for continuous projection modeling across heterogeneous CT geometries. We first construct a unified ray coordinate system and formulate the corresponding continuous ray-integral field. We then introduce a topology-regularized embedding that organizes X-ray lines by their orientation and spatial offset while avoiding the collapse of central rays, providing a favorable domain for projection interpolation and INR-based modeling. Finally, we map parallel-beam, fan-beam, and static CT measurements into the \ourspaceab{} as different sampling trajectories and formulate projection completion and cross-geometry synthesis. 

\subsection{\ourspace{}}\label{sec:space}

The \ourspaceab{} reorganizes the conventional Radon coordinates into a directional coordinate $\hat{\theta}$ and a nonnegative radial coordinate $\rho$. The resulting representation covers the complete family of two-dimensional X-ray lines while preserving their intrinsic geometric relationships. Different CT acquisition geometries can therefore be described as different sampling patterns over the same underlying ray domain.

\subsubsection{Direction Coordinate $\hat{\theta}$}

To construct the directional coordinate, we first consider the inherent symmetry of the Radon transform:
\begin{equation}
    \mathcal{R}f(\theta,s)
    =
    \mathcal{R}f(\theta+\pi,-s).
    \label{eq:radon_symmetry}
\end{equation}
Geometrically, $(\theta,s)$ and $(\theta+\pi,-s)$ represent the same physical X-ray line with opposite normal directions. Based on this equivalence, we absorb the sign of $s$ into the angular coordinate and define
\begin{equation}
\hat{\theta}
=
\begin{cases}
\theta, & s\geq 0,\\
\theta+\pi, & s<0,
\end{cases}
\qquad
\hat{\theta}\in[0,2\pi).
\label{eq:theta_hat}
\end{equation}

Under this representation, the two sides of the object are distinguished by different angular directions over the entire $2\pi$ range, rather than by positive and negative values of $s$. The resulting angular coordinate therefore provides a directionally consistent description of X-ray lines while preserving their physical orientation relationships.

\subsubsection{Radial Coordinate $\rho$}

Once the sign of $s$ has been incorporated into $\hat{\theta}$, the remaining radial information is simply the perpendicular distance $|s|$ between the X-ray line and the object center. We therefore define
\begin{equation}
\rho=\Psi(|s|),
\label{eq:rho}
\end{equation}
where $\Psi$ is a continuous, strictly increasing mapping from nonnegative physical distances to nonnegative radial coordinates. Its monotonicity preserves the distance ordering of X-ray lines, while allowing their radial placement in the new domain to be adjusted for continuous modeling.

The direct choice $\Psi(a)=a$ places each line at its physical distance from the center. However, this choice causes all central rays to collapse to the origin after conversion to Cartesian coordinates. We therefore leave the specific form of $\Psi$ to Sec.~\ref{sec:topology}, where this degeneracy is examined and a regularized radial mapping is introduced.

Together, $\hat{\theta}$ and $\rho$ provide a geometry-independent description of the underlying X-ray line:
\begin{equation}
T:(\theta,s)\mapsto(\hat{\theta},\rho)
=
\begin{cases}
\bigl(\theta,\Psi(s)\bigr), & s\geq0,\\
\bigl(\theta+\pi,\Psi(-s)\bigr), & s<0,
\end{cases}
\label{eq:grs_mapping}
\end{equation}
where angular coordinates are taken modulo $2\pi$.

Accordingly, we define the directional--radial coordinate domain as
\begin{equation}
\mathcal{G}
=
\left\{
(\hat{\theta},\rho)
\mid
\hat{\theta}\in[0,2\pi),\;
\rho\in\Psi([0,\infty))
\right\}.
\label{eq:grs_domain}
\end{equation}

\subsubsection{Continuous Ray-Integral Field}

With the above coordinates, we construct a Cartesian representation
of X-ray lines through
\begin{equation}
u=\rho\cos\hat{\theta},
\qquad
v=\rho\sin\hat{\theta}.
\label{eq:grs_uv_coordinates}
\end{equation}
Here, $(\hat{\theta},\rho)$ serves as an intermediate geometric parameterization, whereas $(u,v)$ provides the Cartesian domain for continuous projection modeling.

The corresponding Cartesian ray domain is
\begin{equation}
\mathcal{U}_{\Psi}
=
\left\{
\bigl(
\rho\cos\hat{\theta},
\rho\sin\hat{\theta}
\bigr)
\mid
(\hat{\theta},\rho)\in\mathcal{G}
\right\}.
\label{eq:grs_uv_domain}
\end{equation}
For each $(u,v)\in\mathcal{U}_{\Psi}$, let
$r=\sqrt{u^{2}+v^{2}}$, with $r>0$. Its associated physical X-ray line is
\begin{equation}
\ell_{u,v}
=
\left\{
(x,y)\in\mathbb{R}^{2}
\;\middle|\;
\frac{u}{r}x+\frac{v}{r}y
=
\Psi^{-1}(r)
\right\}.
\label{eq:grs_uv_line}
\end{equation}
The continuous ray-integral field is then defined directly over
the Cartesian domain:
\begin{equation}
P_f(u,v)
=
\int_{\ell_{u,v}}
f(x,y)\,\mathrm{d}\ell,
\qquad
(u,v)\in\mathcal{U}_{\Psi},
\label{eq:grs_integral}
\end{equation}
where $\mathrm{d}\ell$ denotes the arc-length element along
$\ell_{u,v}$.

Each point $(u,v)$ therefore identifies an X-ray line, while the corresponding field value gives the integral of the object along that line. A particular CT acquisition geometry does not alter this underlying field, but only determines where it is sampled. Specifically, an acquisition geometry can be represented by a sampling set
\begin{equation}
\Gamma_{\mathrm{geo}}
=
\left\{
(u_i,v_i)
\right\}_{i=1}^{N}
\subset\mathcal{U}_{\Psi},
\label{eq:geometry_trajectory}
\end{equation}
where each $(u_i,v_i)$ corresponds to one measured X-ray line. Parallel-beam, fan-beam, and static CT can thus be regarded as different sampling patterns over the same continuous ray-integral field. This shared representation enables continuous projection completion, multi-geometry joint modeling, and cross-geometry projection synthesis by querying the field at the corresponding ray coordinates.

\begin{figure*}[t]
  \begin{center}
  \includegraphics[width = 0.7\linewidth]{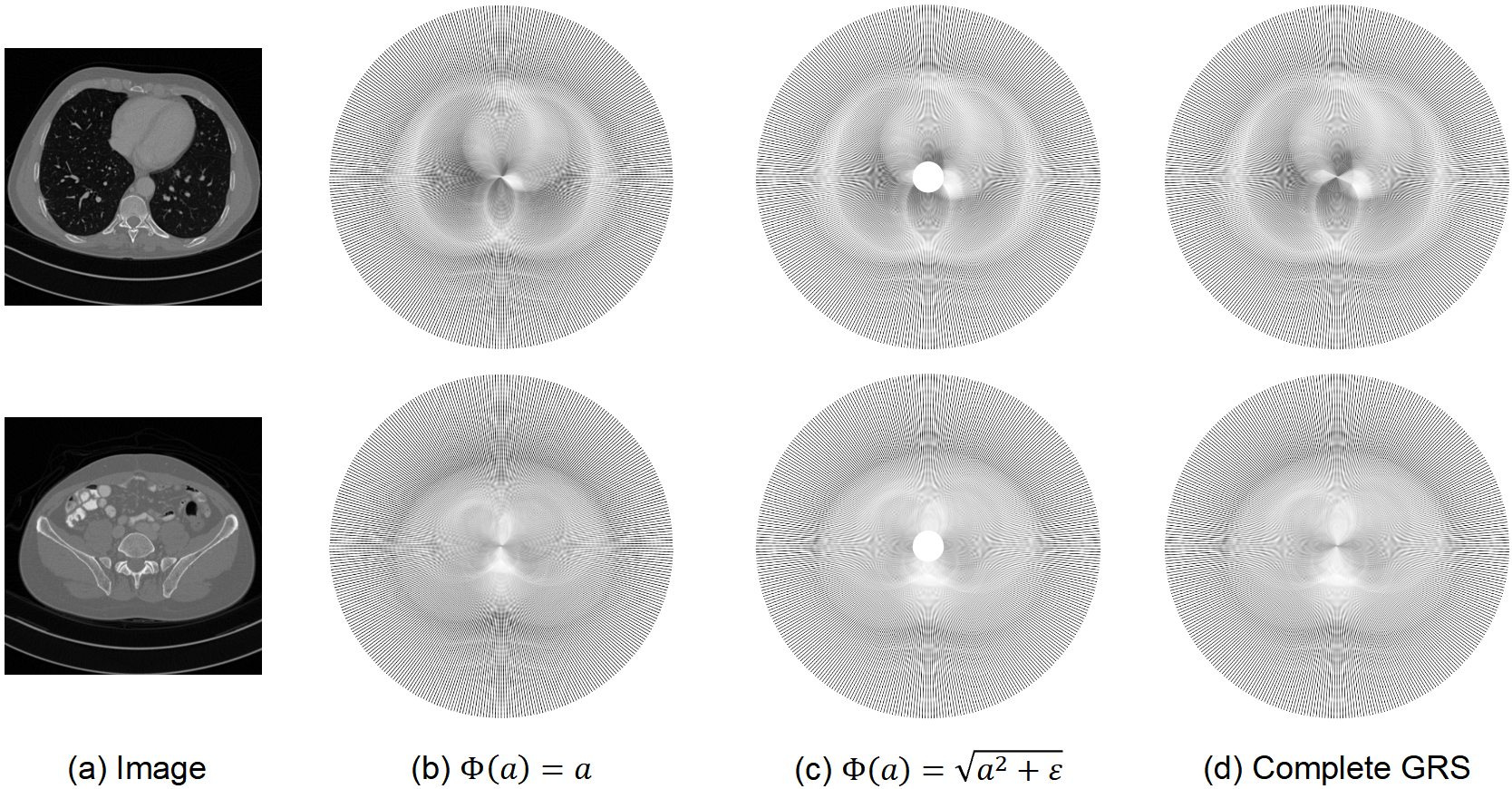}
   \caption{Structure of the proposed \ourspaceab{} illustrated using two representative examples. (b) Direct polar embedding with $\Psi(a)=a$: all central rays with $\rho=0$ collapse to a single point at the origin. (c) Radial buffering with $\Psi(a)=\sqrt{a^2+\varepsilon}$: the central rays are distributed along a circle of radius $\sqrt{\varepsilon}$ according to their directions, avoiding their collapse but leaving an empty central region in the embedded domain. (d) Completed \ourspaceab{}: directionally consistent structural filling regularizes the empty central region, producing a dense, continuous, and smoother coordinate domain for INR-based projection modeling.}
   \label{fig:show}
   \end{center}
\end{figure*}

\subsection{Topological Regularization of the \ourspace{}}\label{sec:topology}

The Cartesian representation introduced above depends on the choice of the radial mapping $\Psi$. To determine this mapping, we first consider the unregularized choice $\Psi(a)=a$, under which $\rho=|s|$:
\begin{equation}
u=|s|\cos\hat{\theta},
\qquad
v=|s|\sin\hat{\theta}.
\label{eq:naive_embedding}
\end{equation}
As illustrated in Fig.~\ref{fig:show}(a), this direct embedding maps all central rays with $\rho=0$ to the same Cartesian point $(u,v)=(0,0)$. Central rays with different orientations can have different projection values, so collapsing them to a single coordinate prevents a single-valued field from retaining their angular variation. This motivates the requirement $\Psi(0)>0$ in the Cartesian construction.

To avoid this collapse while preserving radial ordering, we specify the radial mapping as
\begin{equation}
\Psi(a)=\sqrt{a^{2}+\varepsilon},
\qquad a\geq0,\quad\varepsilon>0.
\label{eq:regularized_radius}
\end{equation}
With this choice, $\rho=\Psi(|s|)=\sqrt{s^{2}+\varepsilon}$, and the Cartesian coordinates become:
\begin{equation}
u=\sqrt{s^{2}+\varepsilon}\cos\hat{\theta},
\qquad
v=\sqrt{s^{2}+\varepsilon}\sin\hat{\theta}.
\label{eq:regularized_embedding}
\end{equation}

Since $\Psi$ is strictly increasing on $[0,\infty)$, the radial ordering of X-ray lines is preserved. As illustrated in Fig.~\ref{fig:show}(b), the radial buffer distributes central rays along a circle of radius $\sqrt{\varepsilon}$, allowing their projection values to vary with direction instead of being assigned to a single coordinate.

However, the radial buffer introduces an empty inner region with
$u^{2}+v^{2}<\varepsilon$, which contains no physical X-ray measurements. To reduce the resulting discontinuity in the spatial support presented to the neural model, we further introduce an auxiliary directional filling strategy. Specifically, for each angular direction $\hat{\theta}$, the projection value of the corresponding central ray is extended radially into the inner region:
\begin{equation}
\begin{aligned}
\widetilde{P}_f(r\cos\hat{\theta},r\sin\hat{\theta})
&=
P_f(\sqrt{\varepsilon}\cos\hat{\theta},
               \sqrt{\varepsilon}\sin\hat{\theta}),\\
&\qquad 0<r<\sqrt{\varepsilon}.
\end{aligned}
\label{eq:central_filling}
\end{equation}
Here, $\widetilde{P}_f$ denotes an auxiliary extension of the physical ray-integral field $P_f$, defined by copying the inner-boundary value along each radial direction. These auxiliary samples are introduced solely for regularizing the continuous neural representation and do not correspond to additional physical X-ray measurements. The origin is excluded because the extended values generally depend on direction.

As illustrated in Fig.~\ref{fig:show} (c), the combination of radial buffering and directional filling produces a more regular and spatially balanced embedding of the \ourspaceab{}. Importantly, this procedure modifies only the coordinate embedding used for neural modeling. It does not alter the underlying physical ray parameterization or the measured projection values. The resulting representation provides a favorable domain for learning the continuous projection field from finite and potentially irregular measurements.

\subsection{Unified Representation Across Heterogeneous Geometries}

With the \ourspaceab{} defined above, different CT acquisition systems can be expressed within the same ray domain by mapping their native measurements to the corresponding GRS coordinates. As illustrated in Fig.~\ref{fig:geometries}, the acquisition geometries considered in this work differ substantially in their source--detector configurations and native parameterizations. Nevertheless, each measured ray can be uniquely characterized by its orientation and spatial offset, allowing these heterogeneous measurements to be interpreted as different sampling trajectories of the same continuous ray-integral field.

\subsubsection{Circular-Trajectory Parallel- and Fan-Beam CT}

For parallel-beam CT, the measurements are naturally parameterized by the Radon coordinates $(\theta,s)$. They can therefore be mapped directly to the \ourspaceab{} through Eqs.~\eqref{eq:theta_hat} and~\eqref{eq:rho}.

For fan-beam CT, each ray is specified by the source rotation angle $\beta$ and detector coordinate $\xi$. Let $D_{\mathrm{so}}$ and $D_{\mathrm{sd}}$ denote the source-to-isocenter and source-to-detector distances, respectively. Under the geometric convention illustrated in Fig.~\ref{fig:geometries}, the equivalent GRS coordinates can be written directly as
\begin{equation}
\rho
=
\Psi\!\left(
\frac{D_{\mathrm{so}}|\xi|}
{\sqrt{D_{\mathrm{sd}}^{2}+\xi^{2}}}
\right),
\label{eq:fan_rho}
\end{equation}
and
\begin{equation}
\hat{\theta}
=
\begin{cases}
\displaystyle
\beta+\arctan\!\left(\frac{\xi}{D_{\mathrm{sd}}}\right),
& \xi\geq 0,\\[6pt]
\displaystyle
\beta+\arctan\!\left(\frac{\xi}{D_{\mathrm{sd}}}\right)+\pi,
& \xi<0,
\end{cases}
\pmod{2\pi}.
\label{eq:fan_theta}
\end{equation}

These expressions associate every fan-beam measurement with its underlying physical X-ray line in the \ourspaceab{}. Importantly, this mapping involves only an analytical coordinate transformation and does not require interpolation onto a prescribed parallel-beam grid. Fan-beam measurements can therefore be retained at their original sampling locations and incorporated directly into the continuous ray representation.

\subsubsection{Linearly Distributed Source Static CT}

Static CT employs a substantially different acquisition configuration, consisting of a discrete linear source array and an opposing detector array. Let the source and detector arrays lie at $y=-D_{\mathrm{s}}$ and $y=D_{\mathrm{d}}$, respectively, where $D_{\mathrm{s}},D_{\mathrm{d}}>0$. The orthogonal distance between the arrays is therefore $D=D_{\mathrm{s}}+D_{\mathrm{d}}$. Let $l$ and $t$ denote the source and detector coordinates along their respective arrays, so that each measured ray connects the points $(l,-D_{\mathrm{s}})$ and $(t,D_{\mathrm{d}})$. Each source--detector pair determines an X-ray line, whose corresponding GRS coordinates are given by
\begin{equation}
\rho
=
\Psi\!\left(
\frac{|D_{\mathrm{d}}l+D_{\mathrm{s}}t|}
{\sqrt{D^{2}+(l-t)^{2}}}
\right).
\label{eq:static_rho}
\end{equation}
and
\begin{equation}
\hat{\theta}
=
\begin{cases}
\displaystyle
\arctan\!\left(\frac{l-t}{D}\right),
& D_{\mathrm{d}}l+D_{\mathrm{s}}t\geq0,\\[6pt]
\displaystyle
\arctan\!\left(\frac{l-t}{D}\right)+\pi,
& D_{\mathrm{d}}l+D_{\mathrm{s}}t<0,
\end{cases}
\pmod{2\pi}.
\label{eq:static_theta}
\end{equation}

Although the resulting sampling pattern is highly nonuniform and differs markedly from those of circular parallel- and fan-beam CT, the corresponding measurements remain samples of the same underlying ray-integral field in the \ourspaceab{}. The differences among these acquisition systems are therefore reflected only in their sampling trajectories, rather than in the representation itself. This provides a unified description of both conventional rotational geometries and nonstandard static configurations without requiring geometry-to-geometry rebinning.

\subsection{Continuous Projection Modeling via INR}
\label{sec:inr}

Once heterogeneous projection measurements are represented in the \ourspaceab{}, projection modeling can be formulated as continuous function approximation over the shared ray domain. We employ an implicit neural representation (INR) to recover the underlying ray-integral field from the available discrete measurements.

Let $g_{\phi}$ denote a coordinate-based multilayer perceptron (MLP) parameterized by $\phi$. Following the topology-regularized mapping defined in Eq.~\eqref{eq:regularized_embedding}, each measured ray is represented by its Cartesian coordinates $(u,v)$. The INR takes these coordinates as input and predicts the corresponding ray-integral value:
\begin{equation}
g_{\phi}(u,v)\approx P_f(u,v).
\label{eq}
\end{equation}
This formulation avoids the angular discontinuity at the $0$--$2\pi$ boundary while retaining the topology-regularized organization of the GRS. The network therefore learns the continuous ray-integral field directly from the Cartesian ray coordinates.

Given $N$ measured projection samples, we define the measurement set as $\mathcal{D}=\{(u_i,v_i,p_i)\}_{i=1}^{N}$, where $(u_i,v_i)$ denotes the Cartesian GRS coordinates of the $i$-th measured X-ray line and $p_i$ denotes its measured projection value, i.e., the corresponding X-ray line integral. The INR parameters are optimized by fitting the measured ray-integral samples:
\begin{equation}
\phi^{*}
=
\arg\min_{\phi}
\sum_{i=1}^{N}
\left|
g_{\phi}(u_i,v_i)
-
p_i
\right|.
\label{eq:inr_optimization}
\end{equation}
Because measurements acquired under different geometries of the same object correspond to samples of the same continuous ray-integral field, they can be jointly included in $\mathcal{D}$ and fitted using the same optimization objective.

After training, projection synthesis becomes a coordinate-querying operation. For a target geometry, its desired rays are first mapped to the corresponding GRS coordinates and then evaluated using the learned function $g_{\phi}$. Intra-geometry projection completion and cross-geometry projection synthesis are therefore performed within the same continuous representation, differing only in the locations at which the learned field is queried. In particular, projection values under a target geometry can be synthesized without explicitly interpolating between the discrete sinogram grids of the source and target systems.

\subsection{Theoretical Interpretation via Fourier Slice Theorem}

The structural advantage of the proposed \ourspaceab{} can be further interpreted through the Fourier Slice Theorem~\cite{natterer2001mathematics}, which establishes the fundamental connection between the Radon transform and the two-dimensional Fourier transform of the underlying object. Specifically, let $\mathcal{F}_{s}$ denote the one-dimensional Fourier transform with respect to the detector coordinate $s$. The Fourier Slice Theorem states that
\begin{equation}
\mathcal{F}_{s}
\left\{
\mathcal{R}f(\theta,s)
\right\}(\omega)
=
\widehat{f}
\left(
\omega\cos\theta,
\omega\sin\theta
\right),
\label{eq:fourier_slice}
\end{equation}
where $\widehat{f}$ denotes the two-dimensional Fourier transform of $f$, and $\omega$ is the frequency variable dual to $s$. Equation~\eqref{eq:fourier_slice} shows that each projection angle $\theta$ determines the orientation of a radial slice in the Fourier domain, while the variation of the projection signal along $s$ determines the frequency content distributed along that direction.

This relationship provides a useful interpretation of the proposed \ourspaceab{}. Rather than treating projection measurements according to acquisition-dependent detector and view indices, the \ourspaceab{} reorganizes them according to two intrinsic properties of the underlying X-ray lines: their orientation and spatial offset. The compensated angle $\hat{\theta}$ retains the global directional organization of the Radon measurements, whereas the radial coordinate $\rho$ describes the spatial location of the corresponding ray relative to the object center. Such a parameterization is therefore consistent with the intrinsic directional structure revealed by the Radon--Fourier relationship.

From this perspective, the \ourspaceab{} is not merely a coordinate transformation of conventional sinograms, but a structure-aligned representation of the underlying projection field. By preserving the directional organization of Radon measurements while removing acquisition-specific data layouts, the proposed representation provides a more regular domain for continuous function approximation, which is particularly favorable for INR-based projection modeling.

\section{Experimental Setup}\label{sec:setup}

\subsection{Datasets}
We conduct experiments using two CT datasets. For the numerical experiments, we use the 2016 NIH--AAPM--Mayo Clinic Low-Dose CT Grand Challenge dataset~\cite{mccollough2016tu}, which contains 5,351 clinical CT slices from ten patients acquired using a Siemens SOMATOM Definition AS+ scanner. Ten representative two-dimensional slices from patient L067 are selected to generate projection measurements under different acquisition geometries.

For the real-measurement experiments, we use the 2DeteCT dataset~\cite{kiss20232detect}. Specifically, ten consecutive slices (\texttt{slice00001}--\texttt{slice00010}) from the Mode-2 acquisition are selected. This dataset provides real measured fan-beam projections and the corresponding official reconstructions, allowing the proposed method to be evaluated beyond numerically generated projection data.

\subsection{Projection Generation and Acquisition Geometries}

For the Mayo Clinic images, projection measurements are generated using the ASTRA Toolbox~\cite{van2015astra}. To evaluate the proposed representation under different sampling trajectories, we consider parallel-beam, fan-beam, and irregular static CT configurations.

\begin{itemize}
    \item \textbf{Parallel-beam Geometry:} The image size is $512\times512$ pixels with a physical pixel spacing of $1.0 \times 1.0 \text{ mm}^2$. The detector array comprises 736 bins, with a detector bin width of $1.0 \text{ mm}$. The full-view projections are uniformly sampled over a $180^\circ$ angular range.
    
    \item \textbf{Fan-beam Geometry:} The image size is $512\times512$ pixels with a physical pixel spacing of $0.6641\times0.6641~\mathrm{mm}^2$. The source-to-isocenter distance and the source-to-detector distance are configured to $595 \text{ mm}$ and $1085.6 \text{ mm}$, respectively. The flat detector array consists of 736 bins, with a detector bin width of $1.3696 \text{ mm}$. The full-view projections are uniformly sampled over a $360^\circ$ angular range.
    
    \item \textbf{Static CT Geometry:} To evaluate the proposed method under an irregular and nonuniform sampling trajectory, we configure a linear static CT system using ASTRA's vector-based geometry. The discrete X-ray sources are linearly distributed along the X-axis from $-525 \text{ mm}$ to $525 \text{ mm}$ at a fixed Y-coordinate of $-360 \text{ mm}$. The linear detector array comprises 2000 bins with a bin length of $0.5 \text{ mm}$ at a Y-coordinate of $140 \text{ mm}$. The reconstruction volume is $256 \times 256 \text{ mm}^2$ mapped onto a $512 \times 512$ pixel grid.
\end{itemize}

\subsection{Real Measured Data Configuration}

The 2DeteCT data were acquired using a two-dimensional fan-beam configuration with a source-to-object distance of $431.02~\mathrm{mm}$ and a source-to-detector distance of $529.00~\mathrm{mm}$. After each pair of adjacent detector elements is combined, every projection contains 956 detector samples with a spacing of $0.1496~\mathrm{mm}$. The original acquisition contains 3,600 projections uniformly distributed over a full $360^\circ$ rotation.

For each slice, the sparse-view input is constructed by retaining one projection every 40 views, resulting in 90 fan-beam projections with an angular interval of $4^\circ$. The official $1024\times1024$ AGD reconstruction provided by the dataset is used as the reference image.

\section{Results}\label{sec:results}

This section evaluates the proposed \ourspaceab{} from four complementary perspectives. First, we examine its local continuity through detector- and
view-direction interpolation experiments in Sec.~\ref{sec:local_continuity} and further compare it with representative image- and projection-domain INR methods in Sec.~\ref{sec:inr_comparison} to assess its suitability for continuous projection modeling. Second, Sec.~\ref{sec:noise_compatibility} evaluates its robustness to measurement noise and its compatibility with analytical, iterative, and learning-based reconstruction algorithms. Finally,  Sec.~\ref{sec:geometry_generalization} evaluates cross-geometry projection synthesis across parallel-beam, fan-beam, and static CT configurations, while Sec.~\ref{sec:real_data_results} examines the performance of the proposed representation using real measured projections. Additional convergence results comparing the optimization behavior under the two coordinate representations are provided in Appendix~\ref{sec:convergence}.

\subsection{Representation-Level Validation}\label{sec:local_continuity}

We first examine whether the proposed coordinate representation benefits projection interpolation independently of neural learning. We consider interpolation along both the detector and view dimensions, comparing conventional one-dimensional interpolation with a simple neighborhood-based estimator in the \ourspaceab{}.

For each query coordinate, the GRS-based estimator combines the projection values of the six nearest measured rays using distance-based weights. The conventional baselines interpolate along the corresponding detector or angular axis. All interpolated projections are reconstructed using the same FBP procedure, allowing the effect of the coordinate representation to be examined without introducing a learned model.

Table~\ref{tab:representation_validation} summarizes representative results under the 90-view setting. GRS-based interpolation improves the reconstruction performance in both tasks. These results suggest that joint neighborhoods in ray coordinates provide useful complementary information for projection interpolation, while a fixed distance-based estimator does not fully capture the variation of the projection field. This motivates the INR-based modeling introduced in Sec.~\ref{sec:inr}. Complete quantitative results and visual comparisons are provided in Appendix~\ref{app:interpolation_details}.

\begin{table}[t]
\centering
\caption{Representation-level validation under the 90-view
setting. View-direction interpolation uses $\times3$ angular
upsampling. Both methods use the same FBP reconstruction.}
\label{tab:representation_validation}
\setlength{\tabcolsep}{3pt}
\renewcommand{\arraystretch}{1.05}
\small
\begin{tabular}{lccc}
\toprule
Method & PSNR & NMSE & FSIM \\
\midrule
\multicolumn{4}{c}{Detector-direction interpolation} \\
\midrule
1D Interp.
& $30.143\pm1.03$
& $0.1014\pm0.017$
& $0.8566\pm0.019$ \\
GRS Interp.
& $30.786\pm1.01$
& $0.0941\pm0.015$
& $0.8682\pm0.015$ \\
\midrule
\multicolumn{4}{c}{View-direction interpolation ($\times3$)} \\
\midrule
1D Interp.
& $34.000\pm0.90$
& $0.0649\pm0.009$
& $0.9620\pm0.006$ \\
GRS Interp.
& $34.233\pm0.95$
& $0.0632\pm0.010$
& $0.9602\pm0.006$ \\
\bottomrule
\end{tabular}
\end{table}

\subsection{Comparison with State-of-the-art INR Paradigms}\label{sec:inr_comparison}

Following the non-learning validation, we further evaluate the proposed \ourspace{} with learning-based continuous representations. Since \ourspaceab{} explicitly organizes projection measurements over a continuous
ray domain, we primarily compare it with the projection-domain INR method CoIL~\cite{sun2021coil}. We additionally include the image-domain INR methods SCOPE~\cite{wu2023self} and Spener~\cite{tian2025unsupervised} to provide a
broader comparison of reconstruction performance.

Image-domain INRs directly parameterize the reconstructed image as a continuous function of spatial coordinates and therefore do not explicitly recover a continuous representation in the projection domain. Projection-domain INRs, by contrast, model the measured projection function itself and can be queried at arbitrary sampling locations. This property allows additional projection views to be synthesized before reconstruction, with different angular upsampling rates such as $\times2$, $\times3$, and $\times6$ considered in our experiments.

To isolate the effect of the coordinate representation, we use the same INR architecture and optimization settings for all projection-domain experiments. Specifically, we replace the original network used in CoIL with a SIREN-based coordinate MLP~\cite{sitzmann2020implicit} containing 16 hidden
layers. The two projection-domain variants differ only in their input coordinates:
\begin{itemize}
\item \textbf{CoIL (Baseline):} Takes the conventional sinogram coordinates $(\theta, s)$ as input to query the network.
\item \textbf{CoIL w/ \ourspaceab{}:} Takes the Cartesian coordinates from the proposed \ourspace{} as input to query the network.
\end{itemize}
This controlled setting allows the influence of the proposed representation to be evaluated independently of the network architecture.

For implementation, all projection-domain INR models are optimized using Adam with a learning rate of $5\times10^{-6}$ and an $\ell_1$ loss for 20 epochs. For an acquisition containing $P$ input views, the training batch size is set
to $32P$, while the query batch size is $512\times64$. The topology-regularized GRS embedding described in Sec.~\ref{sec:topology} is adopted for our method,
with the radial regularization parameter set to $\varepsilon=0.2$. Unless otherwise specified, all remaining network and optimization settings
are kept identical between CoIL and CoIL w/ \ourspaceab{}. The quantitative results under different input-view and angular-upsampling settings are reported
in Table~\ref{tab:comprehensive_comparison}.

\def\arraystretch{1.1}
\renewcommand{\tabcolsep}{12 pt}{
\begin{table*}[!htbp]
\caption{Comprehensive quantitative comparison across different INR paradigms. While image-domain methods (SCOPE, Spener) directly output a fixed-resolution image (denoted by '-' for upsampling), projection-domain methods (CoIL, Ours) can query the learned continuous manifold at arbitrary angular densities. By exploiting progressive dense upsampling ($\times2$, $\times3$, $\times6$), our \ourspaceab{} effectively bridges the gap and surpasses the image-domain methods even in highly sparse scenarios.}
\label{tab:comprehensive_comparison}
\small
\begin{center}
\begin{tabular}{llcccc}
\toprule[1pt]
Input Views & Method & Upsampling Rate & PSNR & NMSE & FSIM \\
\midrule
\multirow{8}{*}{30 views} 
 & SCOPE & - & 29.842$\pm$0.80 & 0.1044$\pm$0.013 & 0.9123$\pm$0.006 \\
 & Spener & - & 29.603$\pm$1.06 & 0.1079$\pm$0.018 & 0.9089$\pm$0.012 \\
 \cmidrule(l){2-6}
 & CoIL & $\times2$ (60 views) & 24.484$\pm$0.91 & 0.1942$\pm$0.029 & 0.7769$\pm$0.028 \\
 & CoIL & $\times3$ (90 views) & 25.791$\pm$1.19 & 0.1679$\pm$0.030 & 0.8332$\pm$0.024 \\
 & CoIL & $\times6$ (180 views)& 26.432$\pm$1.69 & 0.1577$\pm$0.037 & 0.8782$\pm$0.018 \\
 & CoIL w/ \ourspaceab{} & $\times2$ (60 views) & 25.381$\pm$1.05 & 0.1756$\pm$0.031 & 0.7716$\pm$0.029 \\
 & CoIL w/ \ourspaceab{} & $\times3$ (90 views) & 27.812$\pm$1.12 & 0.1332$\pm$0.027 & 0.8438$\pm$0.028 \\
 & CoIL w/ \ourspaceab{} & $\times6$ (180 views)& 30.049$\pm$1.46 & 0.1035$\pm$0.024 & 0.9152$\pm$0.019 \\
\midrule
\multirow{8}{*}{60 views} 
 & SCOPE & - & 34.236$\pm$0.86 & 0.0630$\pm$0.008 & 0.9567$\pm$0.004 \\
 & Spener & - & 34.468$\pm$1.15 & 0.0617$\pm$0.011 & 0.9563$\pm$0.008 \\
  \cmidrule(l){2-6}
 & CoIL & $\times2$ (120 views)& 32.055$\pm$1.28 & 0.0818$\pm$0.017 & 0.9145$\pm$0.021 \\
 & CoIL & $\times3$ (180 views)& 33.848$\pm$1.40 & 0.0667$\pm$0.015 & 0.9491$\pm$0.014 \\
 & CoIL & $\times6$ (360 views)& 34.182$\pm$1.42 & 0.0642$\pm$0.014 & 0.9540$\pm$0.012 \\
 & CoIL w/ \ourspaceab{} & $\times2$ (120 views)& 32.481$\pm$1.36 & 0.0781$\pm$0.017 & 0.9213$\pm$0.021 \\
 & CoIL w/ \ourspaceab{} & $\times3$ (180 views)& 34.770$\pm$1.49 & 0.0602$\pm$0.014 & 0.9602$\pm$0.013 \\
 & CoIL w/ \ourspaceab{} & $\times6$ (360 views)& 35.223$\pm$1.46 & 0.0571$\pm$0.013 & 0.9641$\pm$0.010 \\
\midrule
\multirow{8}{*}{90 views} 
 & SCOPE & - & 35.891$\pm$0.78 & 0.0520$\pm$0.006 & 0.9726$\pm$0.003 \\
 & Spener & - & 36.579$\pm$0.88 & 0.0481$\pm$0.006 & 0.9743$\pm$0.004 \\
  \cmidrule(l){2-6}
 & CoIL & $\times2$ (180 views)& 36.214$\pm$1.33 & 0.0507$\pm$0.011 & 0.9687$\pm$0.010 \\
 & CoIL & $\times3$ (270 views)& 37.046$\pm$1.31 & 0.0461$\pm$0.010 & 0.9746$\pm$0.007 \\
 & CoIL & $\times6$ (540 views)& 36.964$\pm$1.28 & 0.0464$\pm$0.009 & 0.9738$\pm$0.007 \\
 & CoIL w/ \ourspaceab{} & $\times2$ (180 views)& 36.699$\pm$1.33 & 0.0480$\pm$0.010 & 0.9734$\pm$0.009 \\
 & CoIL w/ \ourspaceab{} & $\times3$ (270 views)& 37.642$\pm$1.36 & 0.0430$\pm$0.009 & 0.9784$\pm$0.006 \\
 & CoIL w/ \ourspaceab{} & $\times6$ (540 views)& 37.512$\pm$1.37 & 0.0437$\pm$0.009 & 0.9769$\pm$0.006 \\
\midrule
\multirow{4}{*}{120 views} 
 & SCOPE & - & 36.825$\pm$0.73 & 0.0467$\pm$0.005 & 0.9803$\pm$0.002 \\
 & Spener & - & 37.767$\pm$0.89 & 0.0420$\pm$0.006 & 0.9820$\pm$0.003 \\
  \cmidrule(l){2-6}
 & CoIL & $\times2$ (240 views)& 38.583$\pm$1.17 & 0.0385$\pm$0.007 & 0.9836$\pm$0.005 \\
 & CoIL w/ \ourspaceab{} & $\times2$ (240 views)& 39.038$\pm$1.12 & 0.0364$\pm$0.006 & 0.9858$\pm$0.004 \\
\midrule
\multirow{4}{*}{180 views} 
 & SCOPE & - & 38.089$\pm$0.65 & 0.0403$\pm$0.004 & 0.9871$\pm$0.001 \\
 & Spener & - & 39.558$\pm$0.83 & 0.0341$\pm$0.004 & 0.9898$\pm$0.002 \\
  \cmidrule(l){2-6}
 & CoIL & $\times2$ (360 views)& 41.275$\pm$0.91 & 0.0280$\pm$0.004 & 0.9921$\pm$0.002 \\
 & CoIL w/ \ourspaceab{} & $\times2$ (360 views)& 41.563$\pm$0.84 & 0.0271$\pm$0.003 & 0.9928$\pm$0.001 \\
\bottomrule[1pt]
\end{tabular}
\end{center}
\end{table*}}

Under highly sparse-view conditions, particularly with 30 or 60 input views, $\times2$ angular upsampling remains insufficient for projection-domain methods to fully compensate for the severe information loss. Consequently, the image-domain methods SCOPE and Spener perform better under this setting by incorporating image-domain priors and physics-based reconstruction constraints. Increasing the query density, however, substantially improves the projection-domain results. With $\times6$ upsampling, CoIL w/ \ourspaceab{} surpasses both SCOPE and Spener across all three metrics for 30 and 60 input views. This improvement is considerably larger than that achieved by conventional CoIL, demonstrating that \ourspace{} provides a more effective continuous representation for recovering densely sampled projections from sparse measurements.

As the number of input views increases, the reconstruction problem becomes less ill-posed, and the advantage of \ourspace{} remains consistent. With 90 input views and only $\times2$ upsampling, CoIL w/ \ourspaceab{} already achieves the best PSNR and NMSE while remaining competitive in FSIM; increasing the rate to $\times3$ further yields the best performance across all metrics. For 120 and 180 input views, the proposed representation outperforms both image-domain methods and conventional CoIL using only $\times2$ upsampling. These results demonstrate that \ourspace{} not only improves projection interpolation under highly sparse sampling but also provides stable gains across a broad range of acquisition densities.

\begin{figure*}[t]
  \begin{center}
  \includegraphics[width = 0.95\linewidth]{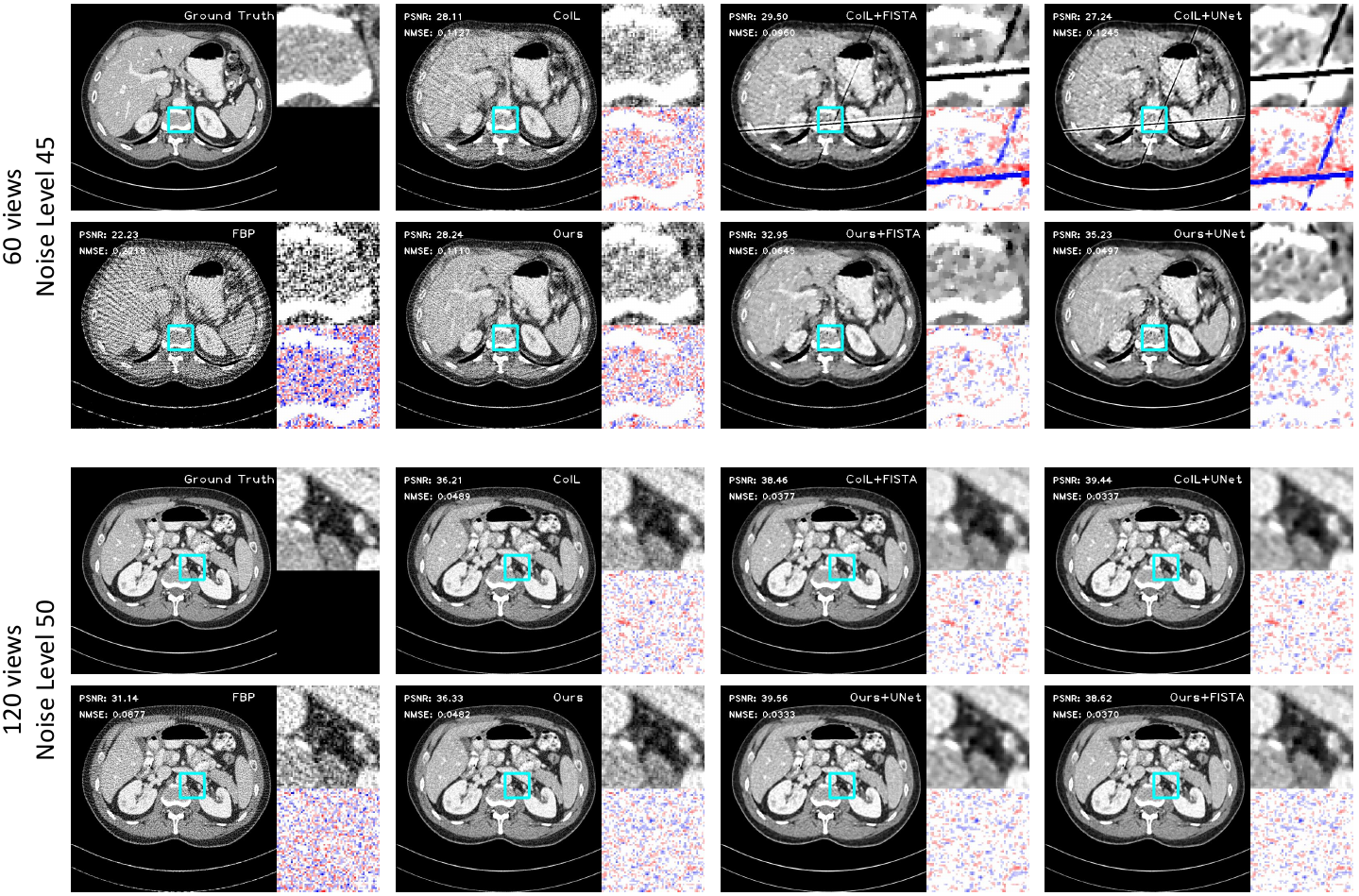}
   \caption{Visual comparison of reconstruction results under noisy conditions. \textbf{Top two rows:} 60-view projections with noise level 45. Conventional CoIL interpolation in the sinogram space introduces structured artifacts, which are  amplified by FISTA-TV and FBP-UNet. The proposed \ourspaceab{} significantly alleviates these artifacts and yields cleaner reconstructions. \textbf{Bottom two rows:} 120-view projections with noise level 50. The display window is [-160,240] HU.}
   \label{fig:noise}
   \end{center}
\end{figure*}

\subsection{Robustness to Noise and Compatibility with Downstream Reconstruction}\label{sec:noise_compatibility}

We further evaluate the robustness of the proposed \ourspaceab{} under noisy acquisition conditions and examine its integration with downstream reconstruction algorithms. Following the experimental protocol of CoIL~\cite{sun2021coil}, we synthesize sparse-view projections and corrupt them with additive white Gaussian noise (AWGN) corresponding to input SNR levels of $I\in\{40,45,50\}$ dB. The same INR-based interpolation framework is then applied either in the conventional sinogram domain or in the proposed \ourspaceab{}, allowing the effect of the representation itself to be isolated under identical learning settings. The recovered projections are subsequently reconstructed using three representative reconstruction methods: analytical FBP, iterative FISTA-TV~\cite{beck2009fast}, and the deep learning-based FBP-UNet~\cite{jin2017deep}. Evaluating these three reconstruction methods allows us to determine whether the improvements introduced by \ourspaceab{} are specific to direct FBP reconstruction or can be consistently transferred to downstream algorithms with substantially different priors and optimization mechanisms. In particular, consistent gains across FBP, FISTA-TV, and FBP-UNet would indicate that \ourspaceab{} improves the underlying projection representation itself, rather than merely favoring a particular reconstruction algorithm.

\def\arraystretch{1.1}
\renewcommand{\tabcolsep}{8 pt}{
\begin{table*}
\caption{PSNR comparison of downstream reconstruction algorithms (FBP, FISTA-TV, and FBP-UNet) using INR-interpolated data with and without \ourspaceab{} under varying noise levels ($\times 2$ interpolation).}
\label{tab:noise_level}
\small
\begin{center}
\begin{tabular}{cccccccc}
\toprule[1pt]
\multirow{2}*{\makecell{Original\\View}} & \multirow{2}*{\makecell{Noise\\Level}} & \multicolumn{3}{c}{CoIL} & \multicolumn{3}{c}{CoIL w/ \ourspaceab{}}\\
\cmidrule(r){3-5}  \cmidrule(r){6-8}
 &  & FBP & FISTA-TV & FBP-UNet & FBP & FISTA-TV & FBP-UNet\\
\midrule
\multirow{3}*{60} & 40 & 25.643$\pm$0.467 & 30.171$\pm$0.743 & 32.593$\pm$1.334 & 25.684$\pm$0.474 & 30.365$\pm$0.588 & 33.099$\pm$1.299  \\
 & 45 & 28.852$\pm$0.609 & 32.238$\pm$0.794 & 32.515$\pm$2.265 & 29.030$\pm$0.633 & 33.650$\pm$0.879 & 35.542$\pm$1.324 \\
 & 50 & 30.771$\pm$0.932 & 35.118$\pm$1.217 & 35.502$\pm$1.381 & 31.056$\pm$1.002 & 35.591$\pm$1.235 & 36.362$\pm$1.479 \\
\midrule
\multirow{3}*{90} & 40 & 27.827$\pm$0.534 & 31.047$\pm$0.643 & 35.780$\pm$1.011 & 27.874$\pm$0.569 & 31.187$\pm$0.651 & 36.584$\pm$1.037 \\
 & 45 & 31.532$\pm$0.516 & 35.092$\pm$0.799 & 36.283$\pm$1.235 & 31.727$\pm$0.509 & 35.342$\pm$0.672 & 37.196$\pm$0.947 \\
 & 50 & 34.096$\pm$0.826 & 37.187$\pm$0.841 & 37.834$\pm$1.144 & 34.405$\pm$0.808 & 37.402$\pm$0.824 & 38.224$\pm$1.169  \\
\midrule
\multirow{3}*{120} & 40 & 29.166$\pm$0.581 & 31.471$\pm$0.791 & 36.684$\pm$1.111 & 29.214$\pm$0.602 & 31.501$\pm$0.771 & 37.514$\pm$0.724 \\
 & 45 & 33.092$\pm$0.491 & 36.106$\pm$0.627 & 38.083$\pm$0.755 & 33.192$\pm$0.494 & 36.140$\pm$0.627 & 38.397$\pm$0.727 \\
 & 50 & 35.972$\pm$0.707 & 38.271$\pm$0.758 & 39.199$\pm$0.954 & 36.198$\pm$0.631 & 38.497$\pm$0.776 & 39.518$\pm$0.898 \\
\bottomrule[1pt]
\end{tabular}
\end{center}
\end{table*}}

Quantitative results are summarized in Table~\ref{tab:noise_level}. Across all settings of view numbers and noise levels, projections interpolated within \ourspaceab{} consistently achieve superior reconstruction performance compared to the conventional CoIL pipeline, regardless of the downstream reconstruction algorithm. These improvements are particularly pronounced in sparse-view scenarios, where interpolation accuracy and artifact suppression are most challenging.

A notable phenomenon emerges in the 60-view scenario at a noise level of 45, as illustrated in the first two rows of Fig.~\ref{fig:noise}. Interpolation by the baseline CoIL in the highly geometry-dependent and non-smooth sinogram space introduces structured geometric artifacts. While these artifacts remain relatively mild under standard FBP reconstruction, they are significantly amplified when processed by advanced solvers like FISTA-TV and FBP-UNet. For the learning-based FBP-UNet in particular, these structured interpolation errors act as out-of-distribution inputs. Since these artifacts deviate from the natural data distribution during the training of FBP-UNet, the model struggles to correct them. Instead, the strong learned priors of networks misinterpret and further reinforce these errors, leading to severe image degradation.

In contrast, projections interpolated within \ourspaceab{} exhibit substantially reduced artifact structures and high consistency. By providing a structurally coherent and cleaner projection manifold, our representation ensures that both FISTA-TV and FBP-UNet receive inputs that align better with their expected data distributions. This allows the downstream algorithms to effectively perform denoising and artifact reduction without triggering OOD amplification, achieving significantly higher reconstruction quality in challenging regimes.

\begin{figure*}[t]
  \begin{center}
  \includegraphics[width = 0.95\linewidth]{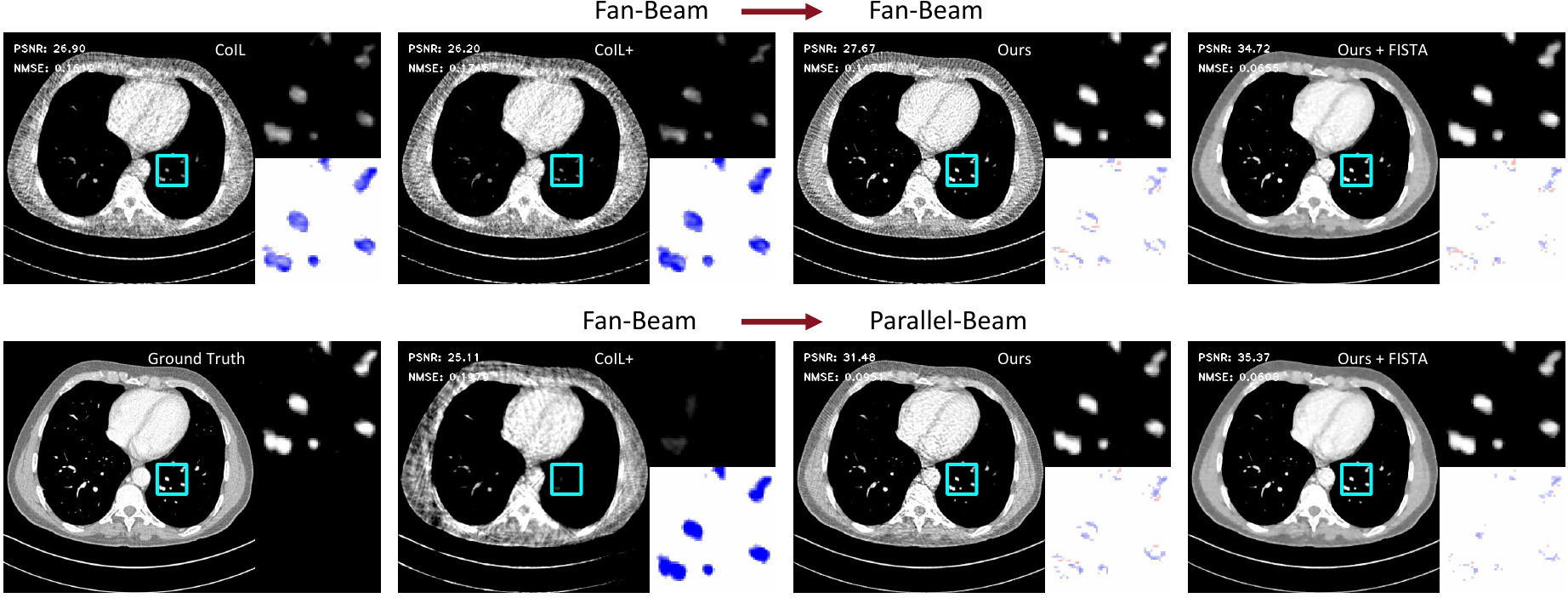}
   \caption{Visual comparison of cross-geometry generalization. All models were trained on 90-view fan-beam projections. \textbf{Top row:} Intra-geometry interpolation results ($90 \to 180$ fan-beam views). \textbf{Bottom row:} Cross-geometry results (training on fan-beam, but querying $180$ parallel-beam views). While the naive coordinate mapping in CoIL+ fails to reconstruct fine anatomical details, our proposed \ourspaceab{} effectively preserves these structures across different geometries. The display window is [-400, 240] HU.}
   \label{fig:fan}
   \end{center}
\end{figure*}

For denser sampling settings, such as the 120-view setting with a noise level of 50 (last two rows of Fig.~\ref{fig:noise}), the interpolation problem becomes less ill-posed, and the visual differences between the baseline CoIL and CoIL w/ \ourspaceab{} become less pronounced. 

Overall, these findings demonstrate that the proposed \ourspaceab{} not only achieves higher interpolation accuracy under noise but also acts as a robust representation. This superior compatibility with downstream reconstruction algorithms prevents artifact amplification, leading to a much more stable and reliable CT reconstruction pipeline.

\def\arraystretch{1.1}
\renewcommand{\tabcolsep}{10 pt}{
\begin{table*}[h]
\caption{Quantitative evaluation of cross-geometry generalization capabilities.}
\label{tab:generalization}
\small
\begin{center}
\begin{tabular}{lllccc}
\toprule[1pt]
Trained Geometry & Target Geometry & Method & PSNR & NMSE & FSIM \\
\midrule
\multirow{12}{*}{Fan-beam 90 view} & \multirow{5}{*}{Fan-beam 180 view} & CoIL & 29.802$\pm$1.23 & 0.1059$\pm$0.021 & 0.8780$\pm$0.023 \\
 &  & CoIL+ & 28.801$\pm$1.29 & 0.1187$\pm$0.022 & 0.8618$\pm$0.024 \\
  &  & CoIL+ \& FISTA-TV & 29.981$\pm$1.41 & 0.1039$\pm$0.021 & 0.8853$\pm$0.022 \\
 &  & CoIL w/ \ourspaceab{} & 30.507$\pm$1.20 & 0.0976$\pm$0.019 & 0.8823$\pm$0.023 \\
 & & \ourspaceab{} \& FISTA-TV & 37.371$\pm$1.09 & 0.0441$\pm$0.008 & 0.9699$\pm$0.004 \\
\cmidrule(r){2-6}
& \multirow{7}{*}{Parallel-beam 180 view} & CoIL & - & - & - \\
  &  & CoIL+ & 25.741$\pm$1.17 & 0.1678$\pm$0.022 & 0.8703$\pm$0.016 \\
    &  & CoIL+ \& FISTA-TV & 24.240$\pm$1.74 & 0.2009$\pm$0.033 & 0.8576$\pm$0.019 \\
    &  & CoIL+ \& FBP-UNet & 25.979$\pm$1.20 & 0.1633$\pm$0.021 & 0.8778$\pm$0.016 \\
  & & CoIL w/ \ourspaceab{} & 34.650$\pm$1.40 & 0.0608$\pm$0.013 & 0.9593$\pm$0.012 \\
  & & \ourspaceab{} \& FISTA-TV & 37.782$\pm$1.01 & 0.0420$\pm$0.007 & 0.9740$\pm$0.004 \\
  & & \ourspaceab{} \& FBP-UNet & 36.131$\pm$1.44 & 0.0513$\pm$0.014 & 0.9670$\pm$0.008 \\
  \midrule
\multirow{22}{*}{Static CT 45 view} & \multirow{3}{*}{Static CT 450 view} & CoIL & 30.625$\pm$1.29 & 0.0963$\pm$0.019 & 0.9192$\pm$0.015 \\
 &  & CoIL+ & 25.451$\pm$0.88 & 0.1738$\pm$0.026 & 0.8760$\pm$0.015 \\
 &  & CoIL w/ \ourspaceab{} & 34.438$\pm$1.27 & 0.0622$\pm$0.013 & 0.9602$\pm$0.009 \\
\cmidrule(r){2-6}
& \multirow{7}{*}{Parallel-beam 180 view} & CoIL & - & - & - \\
  &  & CoIL+ & 25.639$\pm$0.93 & 0.1701$\pm$0.027 & 0.8816$\pm$0.017 \\
  &  & CoIL+ \& FISTA-TV & 25.679$\pm$0.94& 0.1694$\pm$0.027 & 0.8788$\pm$0.017 \\
  &  & CoIL+ \& FBP-UNet & 25.753$\pm$0.94 & 0.1679$\pm$0.0261 & 0.8884$\pm$0.016 \\
  & & CoIL w/ \ourspaceab{} & 33.433$\pm$1.25 & 0.0698$\pm$0.014 & 0.9543$\pm$0.012 \\
  & & \ourspaceab{} \& FISTA-TV & 34.388$\pm$1.18 & 0.0624$\pm$0.012 & 0.9604$\pm$0.007 \\
  & & \ourspaceab{} \& FBP-UNet & 34.462$\pm$1.29 & 0.0620$\pm$0.013 & 0.9607$\pm$0.009 \\
  \cmidrule(r){2-6}
& \multirow{7}{*}{Parallel-beam 720 view} & CoIL & - & - & - \\
  &  & CoIL+ & 25.711$\pm$0.90 & 0.1687$\pm$0.026 & 0.8881$\pm$0.014 \\
  &  & CoIL+ \& FISTA-TV & 25.738$\pm$0.92& 0.1682$\pm$0.026 & 0.8845$\pm$0.016 \\
  &  & CoIL+ \& FBP-UNet & 25.692$\pm$0.90 & 0.1690$\pm$0.026 & 0.8868$\pm$0.015 \\
  & & CoIL w/ \ourspaceab{} & 34.391$\pm$1.29 & 0.0625$\pm$0.013 & 0.9601$\pm$0.009 \\
  & & \ourspaceab{} \& FISTA-TV & 34.602$\pm$1.24 & 0.0610$\pm$0.012 & 0.9622$\pm$0.007 \\
  & & \ourspaceab{} \& FBP-UNet & 33.970$\pm$1.24 & 0.0656$\pm$0.013 & 0.9581$\pm$0.010 \\
  \cmidrule(r){2-6}
  & \multirow{5}{*}{Fan-beam 720 view} & CoIL & - & - & - \\
  &  & CoIL+ & 25.691$\pm$0.91 & 0.1691$\pm$0.026 & 0.8869$\pm$0.015 \\
  &  & CoIL+ \& FISTA-TV & 25.720$\pm$0.92& 0.1685$\pm$0.026 & 0.8832$\pm$0.016 \\
  & & CoIL w/ \ourspaceab{} & 34.344$\pm$1.29 & 0.0629$\pm$0.013 & 0.9603$\pm$0.009 \\
  & & \ourspaceab{} \& FISTA-TV & 34.654$\pm$1.24 & 0.0606$\pm$0.012 & 0.9617$\pm$0.007 \\
\bottomrule[1pt]
\end{tabular}
\end{center}
\end{table*}}

\begin{figure*}[t]
  \begin{center}
  \includegraphics[width = 0.95\linewidth]{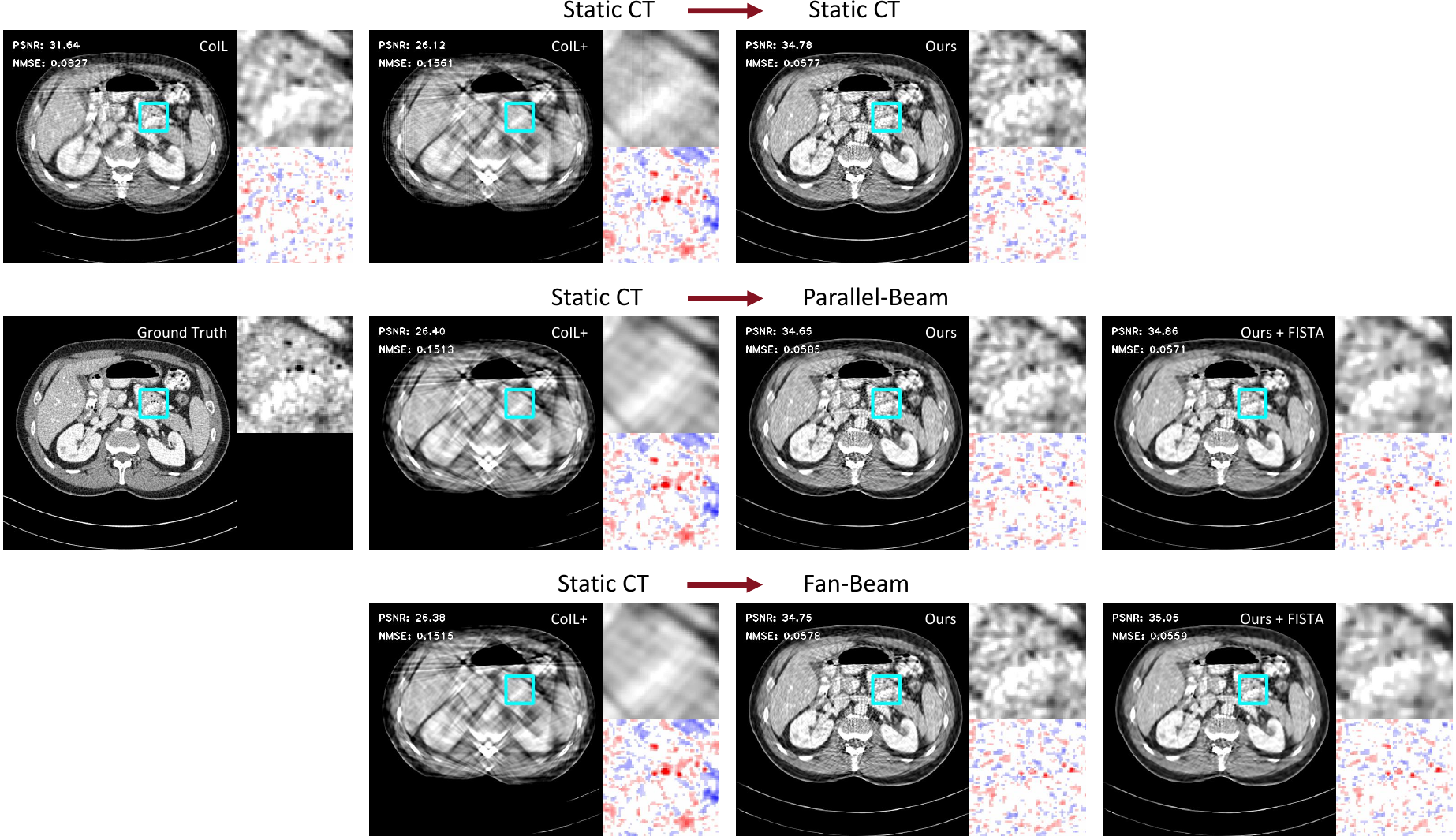}
   \caption{Visual comparison of cross-geometry generalization. All models were trained from 45-view static CT projections. \textbf{Top row:} Intra-geometry results ($45 \to 450$ views static CT). \textbf{Middle row:} Cross-geometry results (trained on static CT, but querying 720 parallel-beam views). \textbf{Bottom row:} Cross-geometry results (trained on static CT, but querying 720 fan-beam views). The highly non-uniform ray distribution of the static source causes the baseline CoIL+ to produce noticeable artifacts across all geometries. In contrast, our \ourspaceab{} robustly enable seamless cross-geometry reconstructions with significantly reduced artifacts. The display window is [-160, 240] HU.}
   \label{fig:static}
   \end{center}
\end{figure*}

\subsection{Generalization Across Diverse Scanning Geometries}\label{sec:geometry_generalization}

We evaluate intra-geometry interpolation, cross-geometry synthesis, and multi-geometry joint modeling using fan-beam and static CT measurements. Three projection-domain variants are compared under the same INR architecture and optimization settings:
\textbf{CoIL} uses native acquisition coordinates;
\textbf{CoIL+} maps rays to conventional parallel-beam coordinates to enable cross-geometry querying; and
\textbf{CoIL w/ \ourspaceab{}} uses the proposed Cartesian
ray coordinates.

To assess downstream compatibility, we reconstruct synthesized standard-geometry projections using FISTA-TV and FBP-UNet. The latter is pretrained on parallel-beam data and applied to synthesized parallel-beam projections without fine-tuning. Our FISTA-TV implementation does not support native static CT, so its evaluation uses synthesized parallel- or fan-beam projections instead.

\subsubsection{Fan-beam Interpolation and Cross-Geometry Synthesis}

We train on 90-view fan-beam measurements and evaluate both intra-geometry interpolation to 180-view fan-beam projections and cross-geometry synthesis of 180-view parallel-beam projections. As reported in Table~\ref{tab:generalization}, conventional CoIL supports interpolation within its native fan-beam coordinates. CoIL+, which maps rays to conventional parallel-beam coordinates, yields lower reconstruction quality in the intra-geometry task, indicating that coordinate conversion alone does not necessarily improve continuous projection modeling. In contrast, CoIL w/ \ourspaceab{} outperforms both baselines.

For cross-geometry synthesis, conventional CoIL cannot be directly queried using parallel-beam ray coordinates because its learned field is parameterized by the native fan-beam acquisition coordinates. Its result is therefore denoted by ``--'' in the table. CoIL+ enables cross-geometry querying through explicit ray-coordinate conversion but achieves limited reconstruction quality. By comparison, \ourspaceab{} provides a shared Cartesian ray domain for both source measurements and target queries, yielding more accurate cross-geometry reconstruction.

Figure~\ref{fig:fan} shows that \ourspaceab{} reduces artifacts and preserves clearer anatomical details compared with CoIL+. The synthesized projections also support further improvements using FISTA-TV and, for the parallel-beam outputs, a pretrained FBP-UNet applied without fine-tuning. These results demonstrate that the proposed representation supports both cross-geometry projection synthesis and reuse of existing downstream reconstruction algorithms.

\subsubsection{Application to Static CT}

We further evaluate \ourspaceab{} on static CT, where fixed, discretely distributed X-ray sources produce highly nonuniform ray sampling. We train on 45-view static CT measurements and consider three tasks: intra-geometry interpolation to 450-view static projections, and cross-geometry synthesis of 720-view parallel-beam and 720-view fan-beam projections. These tasks assess the representation under both irregular input sampling and changes in the target acquisition geometry.

Table~\ref{tab:generalization} shows that \ourspaceab{} achieves better reconstruction quality than CoIL+ across all three tasks. Although CoIL+ enables querying through equivalent parallel-beam coordinates, its performance remains limited under this irregular acquisition. Figure~\ref{fig:static} further shows prominent streak artifacts and structural distortions in the CoIL+ reconstructions, whereas \ourspaceab{} preserves clearer boundaries and finer details across the three target geometries. These results support the effectiveness of the shared Cartesian ray domain for modeling sparsely and nonuniformly sampled projections.

The synthesized standard-geometry projections also enable reuse of existing reconstruction algorithms. Our current FISTA-TV implementation does not support the native static CT operator, but can process the synthesized parallel- or fan-beam projections using the corresponding standard operators. Similarly, the pretrained parallel-beam FBP-UNet is applied to the synthesized parallel-beam projections without fine-tuning. The resulting reconstruction improvements demonstrate that \ourspaceab{} can connect irregular static acquisitions to established reconstruction pipelines without requiring a reconstruction network trained specifically for static CT.

\def\arraystretch{1.1}
\renewcommand{\tabcolsep}{8 pt}{
\begin{table*}[t]
\caption{Quantitative results of multi-geometry joint training. Unlike conventional methods confined to a specific scanning trajectory, our \ourspaceab{} can seamlessly fuse sparse measurements from both parallel-beam and fan-beam geometries to synthesize high-quality full-view projections.}
\label{tab:joint_training}
\small
\begin{center}
\begin{tabular}{lllccc}
\toprule[1pt]
Training Geometry & Target Geometry & Method & PSNR & NMSE & FSIM \\
\midrule
\multirow{4}{*}{Fan-beam 90 views} & \multirow{4}{*}{Fan-beam 360 views} & SCOPE & 34.273$\pm$0.66 & 0.0626$\pm$0.006 & 0.9656$\pm$0.004 \\
 & & Spener & 34.606$\pm$0.92 & 0.0604$\pm$0.008 & 0.9652$\pm$0.006 \\
 \cmidrule(l){3-6}
 &  & CoIL & 31.694$\pm$1.35 & 0.0855$\pm$0.018 & 0.9313$\pm$0.015 \\
 & & CoIL w/ \ourspaceab{} & 34.633$\pm$1.37 & 0.0609$\pm$0.013 & 0.9603$\pm$0.012 \\
\midrule
\multirow{4}{*}{Parallel-beam 90 views}  & \multirow{10}{*}{Parallel-beam 360 views} & SCOPE & 35.891$\pm$0.78 & 0.0520$\pm$0.006 & 0.9726$\pm$0.003 \\
 & & Spener & 36.579$\pm$0.88 & 0.0481$\pm$0.006 & 0.9743$\pm$0.004 \\
  \cmidrule(l){3-6}
 & & CoIL & 37.075$\pm$1.30 & 0.0459$\pm$0.009 & 0.9744$\pm$0.007 \\
 & & CoIL w/ \ourspaceab{} & 37.652$\pm$1.37 & 0.0430$\pm$0.009 & 0.9779$\pm$0.006 \\
\cmidrule(r){1-1} \cmidrule(l){3-6}
\multirow{6}{*}{Par 90 + Fan 90}  & & SCOPE & 36.269$\pm$0.91 & 0.0499$\pm$0.007 & 0.9754$\pm$0.003 \\
 & & Spener & 35.708$\pm$0.98 & 0.0532$\pm$0.007 & 0.9708$\pm$0.004 \\
   \cmidrule(l){3-6}
   & & CoIL & - & - & - \\

 & & CoIL w/ \ourspaceab{} & 39.296$\pm$1.03 & 0.0353$\pm$0.005 & 0.9860$\pm$0.003 \\
  & & \ourspaceab{}+FISTA-TV & 40.454$\pm$0.81 & 0.0308$\pm$0.004 & 0.9853$\pm$0.002 \\
    & & \ourspaceab{}+FBP-UNet & 39.574$\pm$1.07 & 0.0342$\pm$0.005 & 0.9857$\pm$0.003 \\
\bottomrule[1pt]
\end{tabular}
\end{center}
\end{table*}}

\begin{figure*}[t]
  \begin{center}
  \includegraphics[width = 0.85\linewidth]{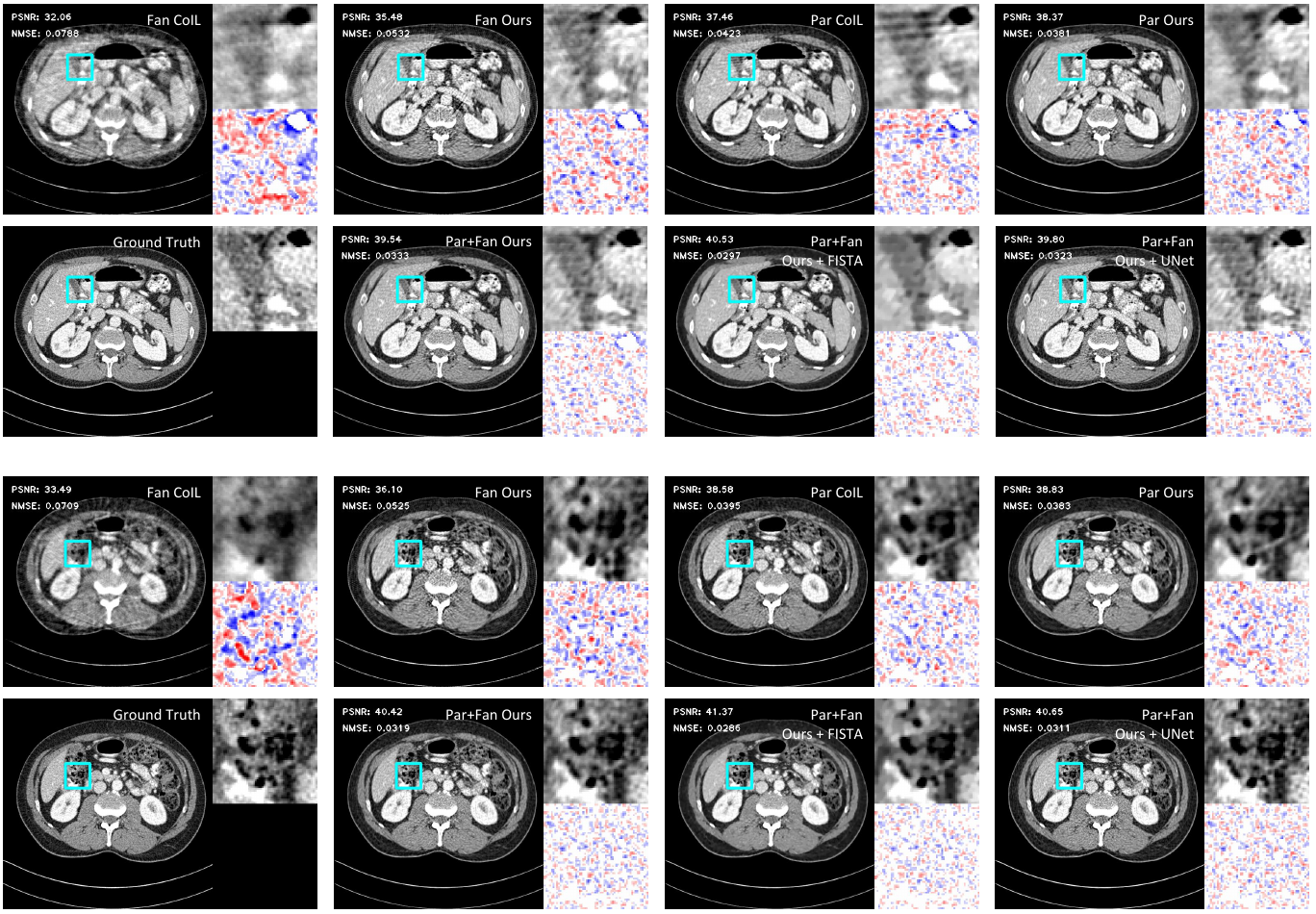}
   \caption{Visual evaluation of multi-geometry joint optimization (Targeting 360-view Parallel-beam reconstruction). \textbf{Top two rows:} Demonstration of artifact suppression. Severe streak artifacts and structural distortions inherent to sparse single-geometry training (Par-only or Fan-only) are effectively eliminated when jointly training on Parallel 90 + Fan 90 views using our \ourspaceab{}. \textbf{Bottom two rows:} Demonstration of detail preservation. The joint optimization paradigm benefits from complementary ray sampling, yielding reconstructions with significantly sharper boundaries and clearer fine anatomical structures compared to individual geometry baselines. The display window is [-160, 240] HU.}
   \label{fig:fan_and_par}
   \end{center}
\end{figure*}

\subsubsection{Multi-Geometry Joint Optimization}

A profound limitation of conventional projection-domain INRs (e.g., CoIL) is their strict dependency on the geometry-specific coordinate grid. Since the geometry of parallel-beam sinogram fundamentally differs from that of fan-beam sinogram, traditional models cannot simultaneously learn data from heterogeneous scanning geometries. By contrast, our proposed \ourspaceab{} functions as a universal, geometry-agnostic ray manifold. Every measured ray, regardless of its source trajectory, is deterministically mapped to the space, allowing the capability for multi-geometry joint optimization.

To validate this, we designed a joint training experiment aiming to synthesize a high-fidelity 360-view parallel-beam sinogram by fusing sparse measurements from different geometries. As reported in Table~\ref{tab:joint_training}, the baseline CoIL is strictly confined to intra-geometry tasks, entirely failing when hybrid inputs (Parallel 90 + Fan 90 views) are introduced (denoted by '-'). While recent methods like SCOPE and Spener can process hybrid data, their performance is hampered by geometric misalignment. In contrast, CoIL w/ \ourspaceab{} inherently supports and excels at this multi-geometry data fusion. 

Crucially, the joint training paradigm (Par 90 + Fan 90) under our framework achieves a remarkable reconstruction performance, substantially outperforming the model trained exclusively on 90-views parallel or fan settings. This indicates that complementary ray sampling benefits continuous field learning. Furthermore, this synthesized data is also highly compatible with downstream algorithms (FISTA-TV and FBP-UNet), further improving the reconstruction quality.

Visual comparisons are also consistent with these quantitative gains. As illustrated in the top two rows of Fig.~\ref{fig:fan_and_par}, the severe view-aliasing and streak artifacts persistently present in single-geometry reconstructions (either Fan-only or Par-only) are effectively eliminated in the joint Par+Fan configuration. The complementary rays from the fan-beam geometry successfully fill the angular information gaps of the sparse parallel-beam data. Moreover, the bottom two rows of Fig.~\ref{fig:fan_and_par} demonstrate that this multi-geometry fusion significantly enhances spatial resolution, allowing the network to recover much clearer and sharper anatomical details that were otherwise blurred or lost in the single-geometry baselines.

\begin{figure*}[t]
    \centering
    \includegraphics[width = 0.95\linewidth]{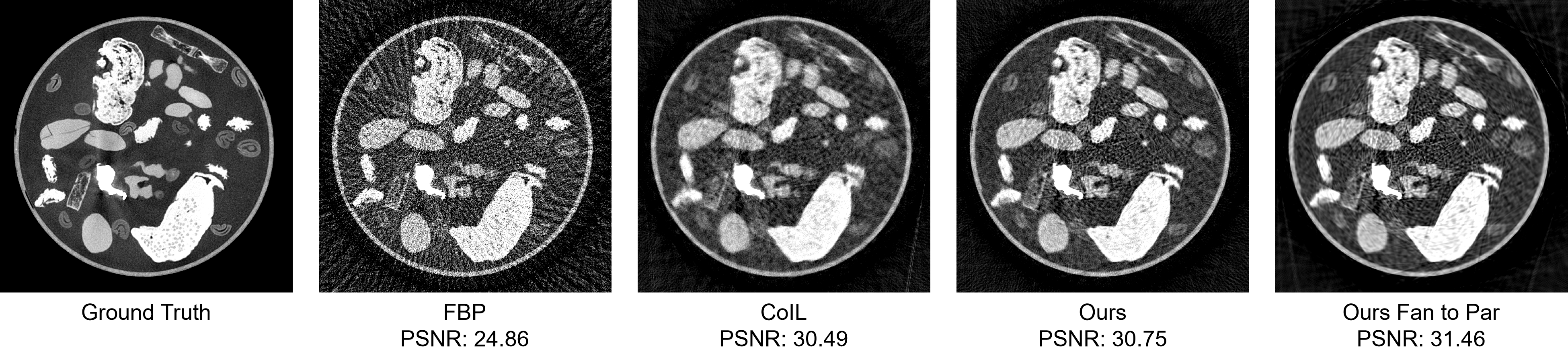}
    \caption{Visual comparison on real measured data from the 2DeteCT dataset. The proposed \ourspaceab{} suppresses sparse-view artifacts, preserves clearer structural details, and enables cross-geometry reconstruction without requiring measured parallel-beam projections.}
    \label{fig:real_data}
\end{figure*}

\def\arraystretch{1.1}
\renewcommand{\tabcolsep}{12 pt}{
\begin{table*}[t]
    \centering
    \caption{Quantitative reconstruction results on ten real measured slices from the 2DeteCT dataset.}
    \label{tab:real_2detect_quantitative}
    \small
    \begin{tabular}{lccc}
        \toprule
        Method
        & PSNR 
        & NRMSE 
        & SSIM  \\
        \midrule
        90-view fan-beam FBP
        & $25.380 \pm 1.17$
        & $0.4342 \pm 0.016$
        & $0.3052 \pm 0.038$ \\

        CoIL (fan 90 $\!\rightarrow\!$ fan 360)
        & $31.257 \pm 1.06$
        & $0.2209 \pm 0.013$
        & ${0.6901 \pm 0.023}$ \\

        CoIL w/ GRS (fan 90 $\!\rightarrow\!$ fan 360)
        & ${31.428 \pm 1.06}$
        & ${0.2166 \pm 0.012}$
        & $0.6978 \pm 0.022$ \\

        CoIL w/ GRS (fan 90 $\!\rightarrow\!$ par 360)
        & ${32.142 \pm 0.93}$
        & ${0.1996 \pm 0.014}$
        & ${0.7492 \pm 0.013}$ \\
        \bottomrule
    \end{tabular}
\end{table*}}

\subsection{Evaluation on Real-World Projections}\label{sec:real_data_results}

We further evaluate the practical robustness of \ourspace{} using the real measured data described in Section~\ref{sec:setup}. Compared with numerically simulated projections, these measurements contain realistic noise, detector imperfections, beam-hardening effects, and other physical inconsistencies.

The measured sparse-view projections are first directly reconstructed using FBP as a reference baseline. We then compare CoIL using conventional sinogram coordinates with CoIL w/ \ourspaceab{} under the same network architecture and optimization settings. Both INRs are queried to obtain 360-view fan-beam projections. In addition, the fan-beam-trained CoIL w/ \ourspaceab{} is directly queried along 360-view parallel-beam ray trajectories to evaluate its cross-geometry generalization capability.

The quantitative results over ten real measured slices are summarized in Table~\ref{tab:real_2detect_quantitative}. Direct FBP from the 90-view measurements achieves only $25.38$ dB PSNR, reflecting the substantial degradation caused by sparse angular sampling. CoIL considerably improves the reconstruction quality to $31.26$ dB. Replacing the conventional sinogram coordinates with \ourspaceab{} further improves the PSNR to $31.43$ dB. The visual comparison on \texttt{slice00010} in Fig.~\ref{fig:real_data} reveals a clearer distinction between the two coordinate representations. CoIL effectively suppresses most sparse-view streak artifacts but tends to produce slightly blurred fine structures and object boundaries. In contrast, CoIL w/ \ourspaceab{} preserves sharper boundaries and clearer structural details, indicating that the proposed ray representation remains effective under realistic acquisition noise and physical inconsistencies.

The advantage of \ourspaceab{} becomes more pronounced in the cross-geometry experiment. Without using any parallel-beam measurements during training, the fan-beam-trained INR can be directly queried along parallel-beam ray trajectories. As reported in the Table, this setting achieves the best performance across all three metrics. The corresponding reconstruction in Fig.~\ref{fig:real_data} also exhibits fewer residual streak artifacts and clearer structural details.

Overall, the real-data experiments demonstrate the robustness of \ourspace{} under realistic acquisition conditions, supporting both intra-geometry projection synthesis and cross-geometry generalization with consistently high-quality reconstruction.

\section{Conclusion}\label{sec:conclusion}

In this paper, we have addressed a fundamental bottleneck in CT reconstruction: the strict entanglement between projection data and specific scanner geometries, which constrained the flexibility and generalization of neural reconstruction models. To overcome this, we proposed the \ourspace{}, a unified, continuous, and geometry-agnostic manifold that provides a standardized representation for heterogeneous X-ray measurements. 

Our findings demonstrate that the \ourspaceab{} serves as more than just a coordinate reparameterization. Instead, it functions as a topological regularizer that bridges the physics of Radon transform with the continuous modeling capabilities of INRs. This establishes a smooth manifold regularity that aligns perfectly with the inductive biases of coordinate-based networks, significantly enhancing the efficiency of neural optimization. Extensive evaluations confirm that this representation not only ensures stable modeling but also facilitates high-quality cross-geometry synthesis from non-standard trajectories. Crucially, the \ourspaceab{} also empowers a synergistic joint optimization paradigm, integrating data from disparate scanning systems into a unified, high-quality neural representation.

Looking forward, the \ourspaceab{} establishes a foundational paradigm for a new generation of geometry-independent imaging algorithms. Beyond 2D geometries, we will focus on the extension of this framework to more complex scenarios, including 3D trajectories and multi-spectral CT applications. Overall, the \ourspaceab{} provides a principled path toward universal CT reconstruction, where a single, unified model can seamlessly inter-operate across diverse imaging platforms, from conventional clinical scanners to emerging static CT systems.

\bibliographystyle{IEEEtran}
\bibliography{bib}

\begin{IEEEbiography}[{\includegraphics[width=1in,height=1.25in,clip,keepaspectratio]{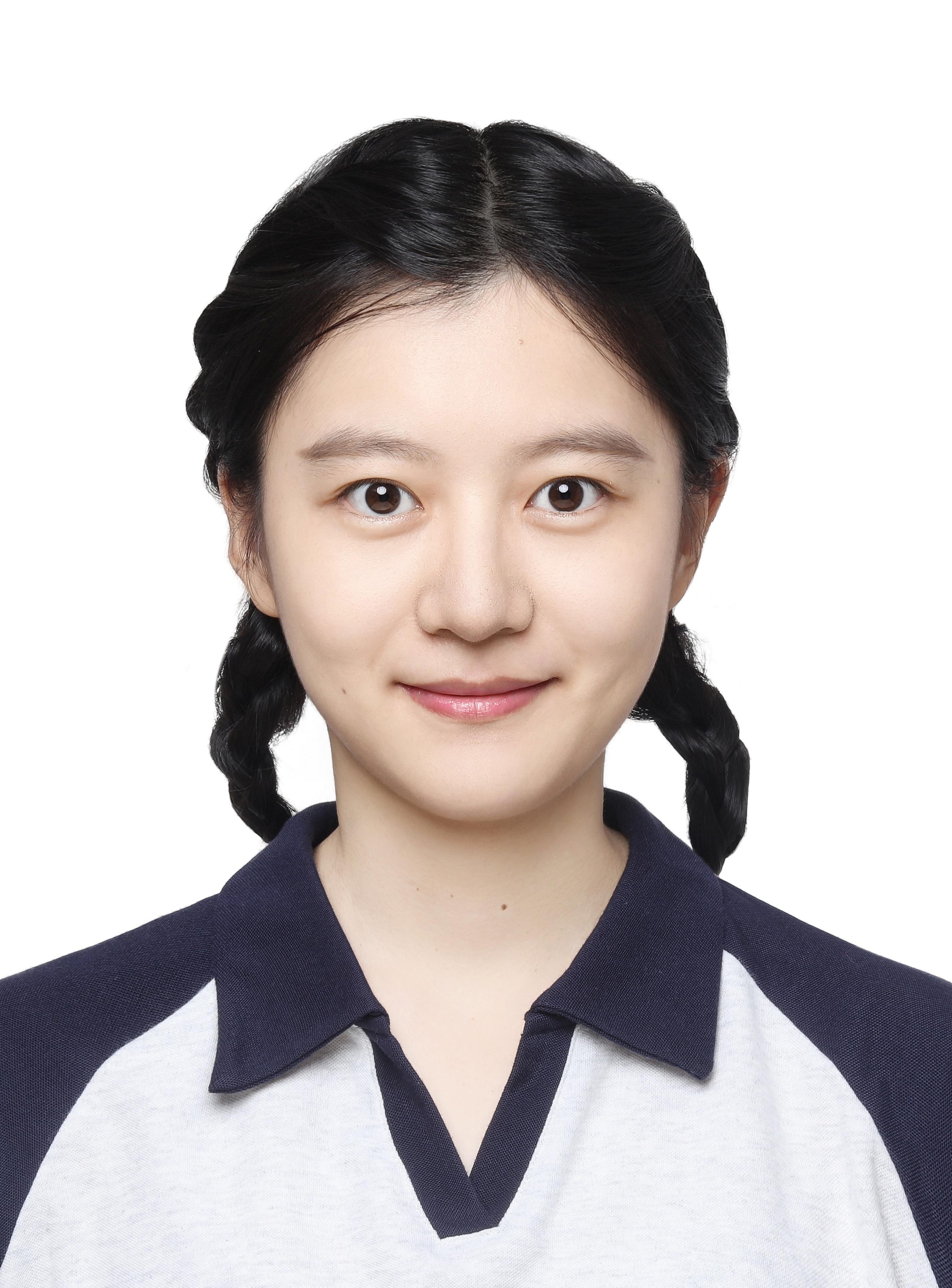}}]{Hui Lin} is currently a Ph.D. candidate with the School of Mathematics and Statistics, Xi'an Jiaotong University, Xi'an, China. Her research interests include computer vision, medical image reconstruction, and deep learning. 
\end{IEEEbiography}

\begin{IEEEbiography}[{\includegraphics[width=1in,height=1.25in,clip,keepaspectratio]{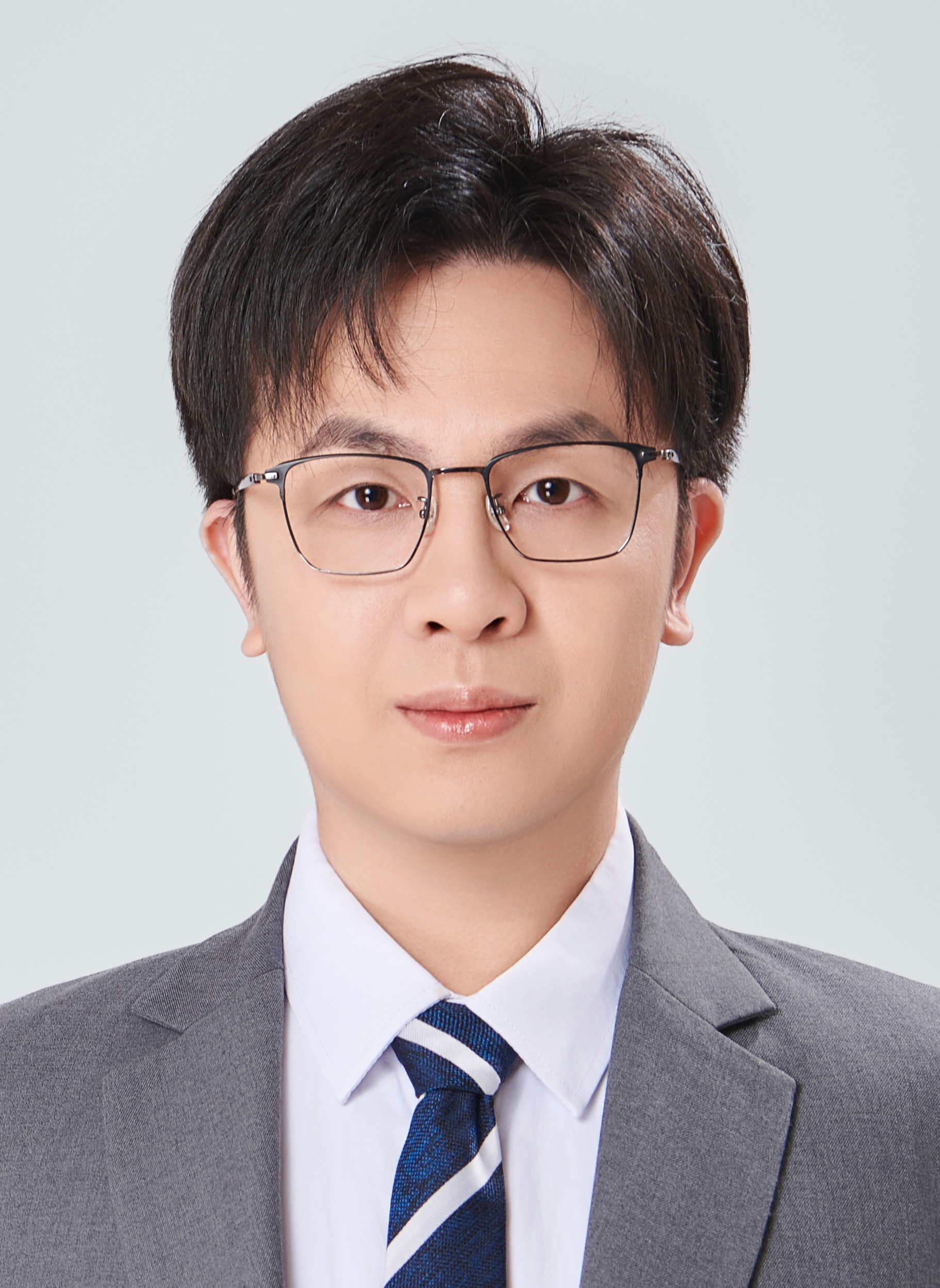}}]{Qi Xie} received the B.Sc. and Ph.D degree from Xi'an Jiaotong University, Xi'an, China, in 2013 and 2020 respectively.  Form 2018 to 2019, he was a Visiting Scholar in Princeton University, Princeton, NJ, USA. 
He is currently an associate professor in School of Mathematics and Statistics, Xi'an Jiaotong University.
His current research interests include model-based deep learning, filter parametrization-based deep learning, rotation equivariant deep learning.
\end{IEEEbiography}

\begin{IEEEbiography}[{\includegraphics[width=1in,height=1.25in,clip,keepaspectratio]{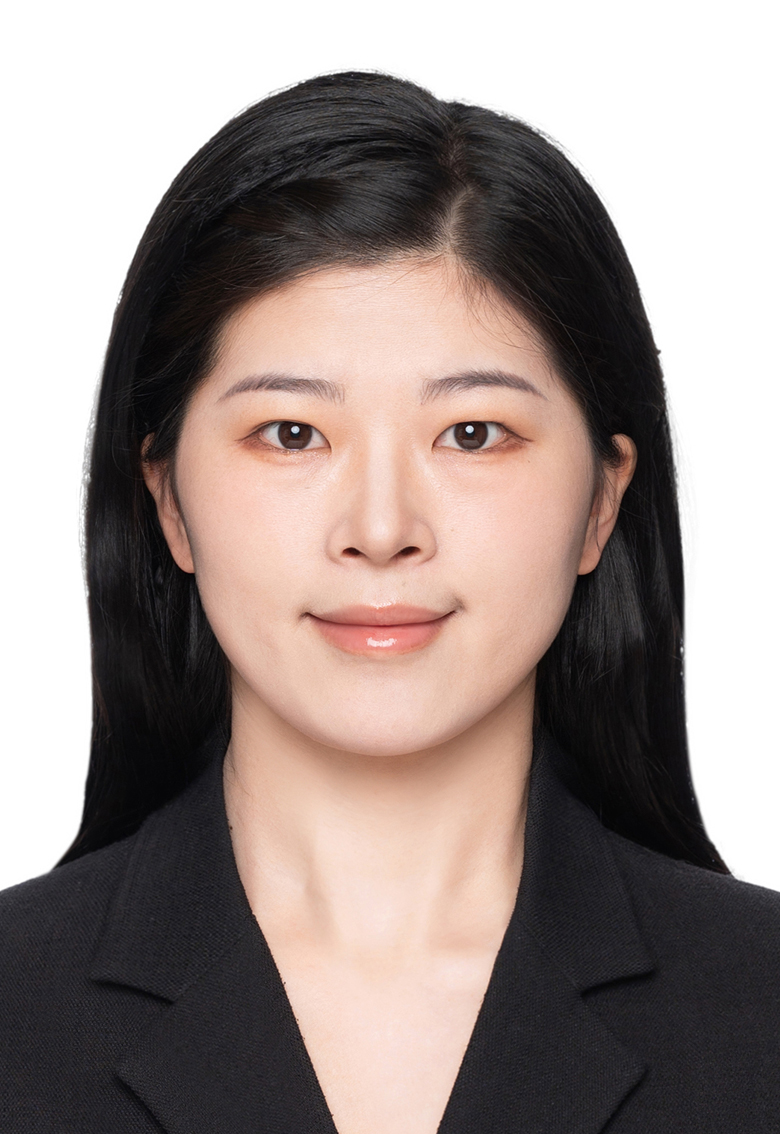}}]{Hong Wang} received the Ph.D. degree from the School of Mathematics and Statistics, Xi'an Jiaotong University, Xi'an, China, in 2021. She was an Intern with the Rhino Bird Elite Talent Program, Tencent, Shenzhen, China, from
2020 to 2022, where she was a Senior Researcher, from 2022 to 2025. She is currently an Associate Professor of Xi’an Jiaotong University. Her research interests include the design of model- and data-driven deep learning techniques for effective and
interpretable image processing, including medical image reconstruction, natural image restoration, and multimodal analysis.
\end{IEEEbiography}

\begin{IEEEbiography}[{\includegraphics[width=1in,height=1.25in,clip,keepaspectratio]{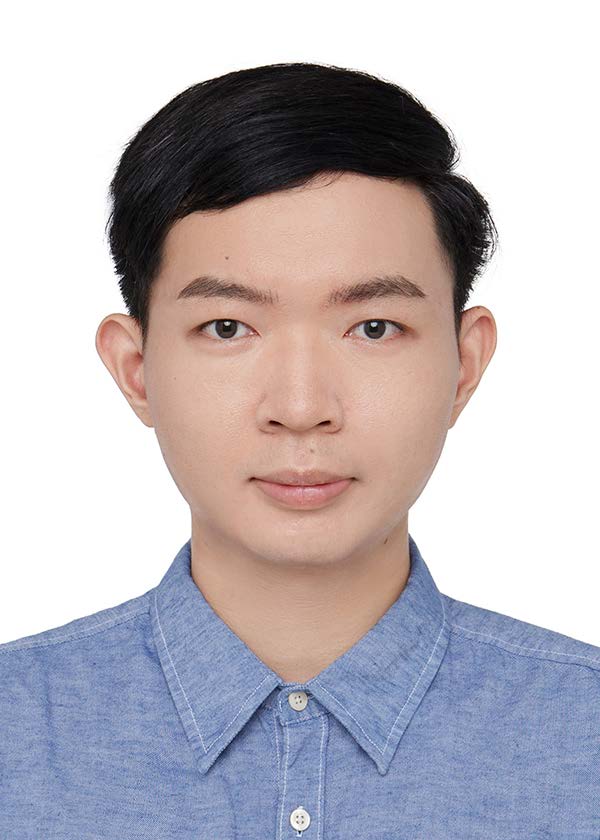}}]{Dong Zeng} is currently the Head of the Medical X-ray Advanced Imagimg Algorithm and Instrument (MiX AIAI) lab, and also an Associate Researcher of School of Biomedical Engineering, Southern Medical University. He is actively involved in developing CT imaging solutions for cutting-edge biomedical research and clinical diagnosis. He has authored more than 50 peer-reviewed articles in prominent journals.
\end{IEEEbiography}

\begin{IEEEbiography}[{\includegraphics[width=1in,height=1.25in,clip,keepaspectratio]{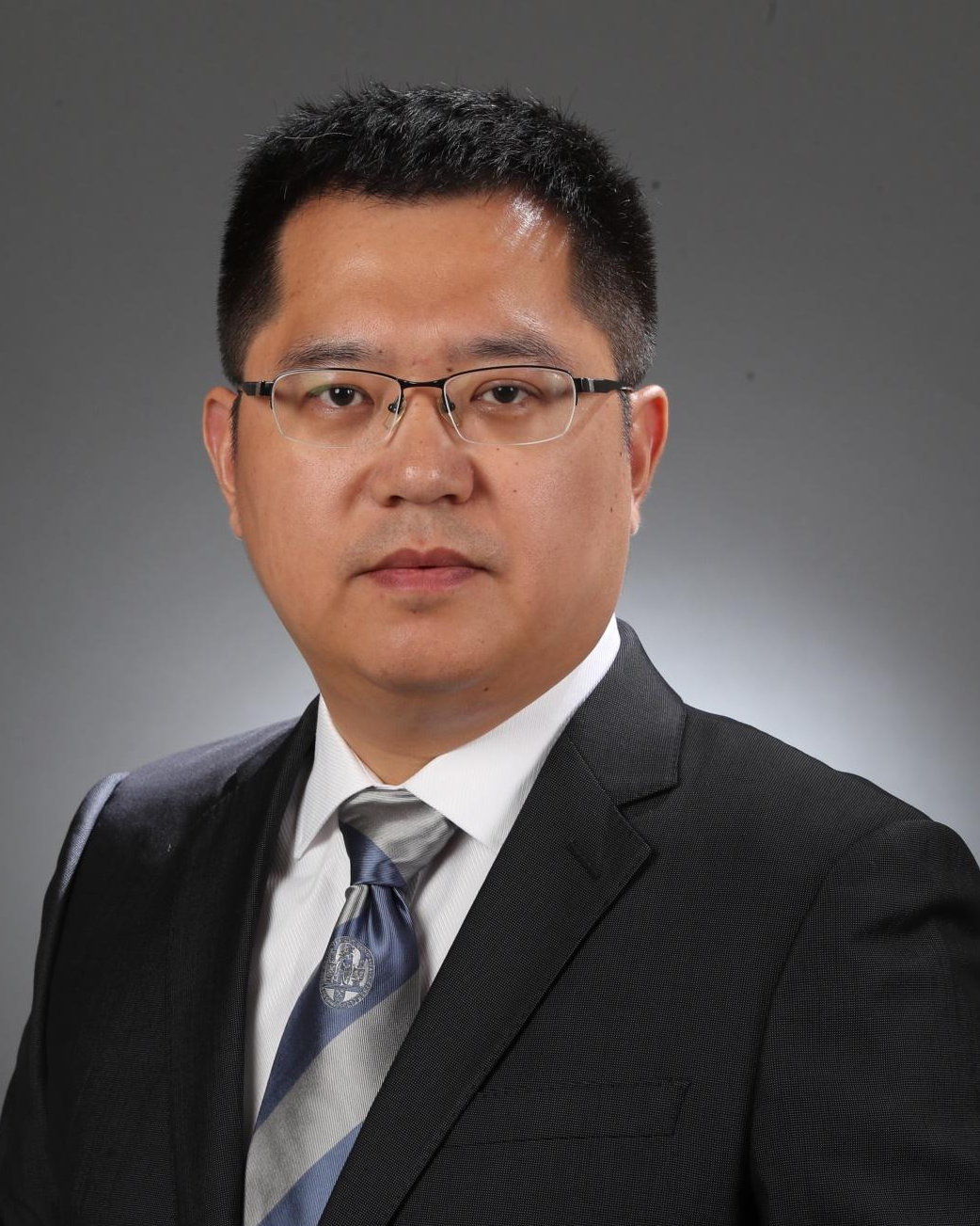}}]{Kai Ye} received the B.S. and M.S. degrees from Wuhan University, Wuhan, China, in 1999 and 2003, respectively, and the Ph.D. degree from Leiden University, Leiden, The Netherlands, in 2008. He is currently a Professor with the School of Automation Science and Engineering, Xi'an Jiaotong University, Xi'an, China. He has participated in several international genomics consortia, including the 1000 Genomes Project, The Cancer Genome Atlas, and the International Cancer Genome Consortium. His research interests include bioinformatics, genomics, machine learning, pattern recognition, and computational analysis of genomic variation.
\end{IEEEbiography}

\begin{IEEEbiography}[{\includegraphics[width=1in,height=1.25in,clip,keepaspectratio]{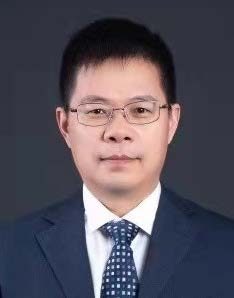}}]{Jianhua Ma} is currently the Head of Research Center for Intelligent Medical Equipment and Devices (IMED), and also a professor with School of Life Science and Technology, Xi’an Jiaotong University. His primary research interests in CT imaging include low-dose CT, data correction, image processing, and deep learning. He has authored more than 100 peer-reviewed articles in prominent journals. He is the Elsevier China Highly Cited Researcher (2022-2024).
\end{IEEEbiography}

\begin{IEEEbiography}[{\includegraphics[width=1in,height=1.25in,clip,keepaspectratio]{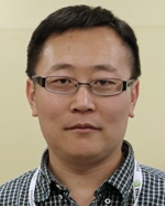}}]{Deyu Meng} received the B.Sc., M.Sc., and Ph.D. degrees from Xi'an Jiaotong University, Xi'an, China, in 2001, 2004, and 2008, respectively. He is currently a professor in School of Mathematics and Statistics, Xi'an Jiaotong University, and adjunct professor in Faculty of Information Technology, The Macau University of Science and Technology. From 2012 to 2014, he took his two-year sabbatical leave in Carnegie Mellon University. His current research interests include model-based deep learning, variational networks, and meta-learning.
\end{IEEEbiography}

\clearpage

\pagenumbering{arabic}
\renewcommand{\thepage}{S-\arabic{page}}

\markboth{SUPPLEMENTARY MATERIAL}{SUPPLEMENTARY MATERIAL}

\twocolumn[{
    \begin{center}
        {\Large\bfseries Supplementary Material\par}
        \vspace{0.6em}
        {\large\bfseries
        Generalized Radon Space:
        Unified Projection Representation Across CT Geometries\par}
        \vspace{1.5em}
    \end{center}
}]

\appendices

\section{Additional Representation-Level Interpolation Experiments}
\label{app:interpolation_details}

This appendix provides the complete non-learning interpolation experiments summarized in Sec.~\ref{sec:local_continuity}. We evaluate interpolation along the detector and view dimensions to investigate whether the coordinate organization of the \ourspaceab{} provides useful neighborhoods for estimating unmeasured projection values.

\subsection{Experimental Protocol}
\label{app:interpolation_protocol}

Conventional detector-direction interpolation estimates a missing sample from neighboring detector positions within the same view. Conventional view-direction interpolation estimates an intermediate projection independently at each detector position using neighboring angular samples. Both approaches therefore use neighborhoods restricted to a single acquisition coordinate axis.

In contrast, GRS-based interpolation selects neighboring measurements according to their distances in the Cartesian ray domain. For each query coordinate, we identify the six nearest measured rays and combine their projection values using distance-based weights. This neighborhood can include measurements from different detector positions and projection directions.

\begin{figure}[htbp]
\centering
\includegraphics[width=0.95\linewidth]{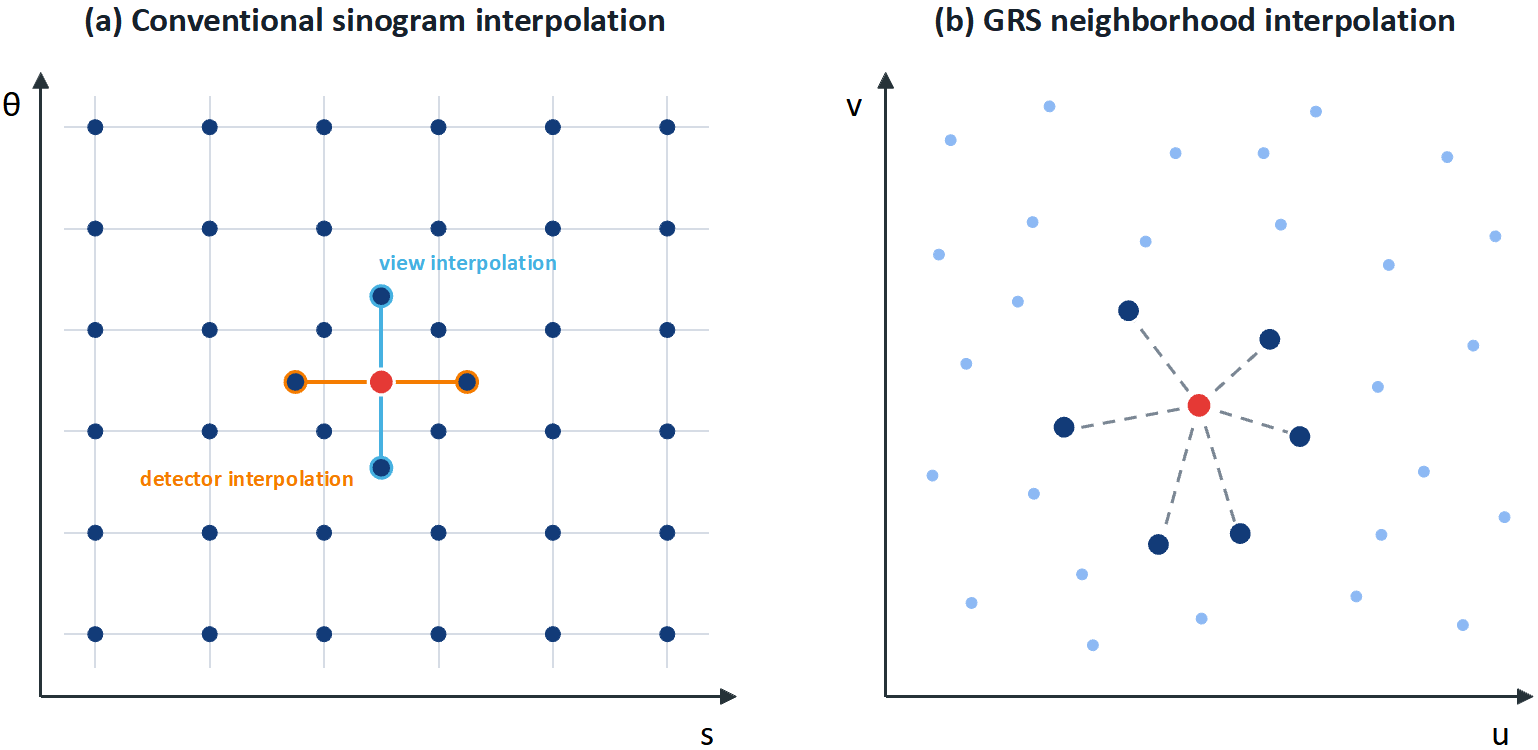}
\caption{Comparison of interpolation neighborhoods. Conventional interpolation uses neighboring samples along the detector or angular axis, whereas GRS-based interpolation uses two-dimensional neighborhoods in the Cartesian ray domain.}
\label{fig:interpolation}
\end{figure}

Figure~\ref{fig:interpolation} illustrates the difference between these interpolation strategies. All interpolated projections are reconstructed using the same FBP procedure. No neural network is used in these experiments.

\subsection{Interpolation along the Detector Dimension}\label{app:detector_interpolation}

We first evaluate the estimation of missing detector samples under 30-, 60-, and 90-view acquisition settings. The conventional baseline performs one-dimensional detector interpolation within each measured view. GRS-based interpolation additionally uses nearby measurements from other views when their Cartesian ray coordinates are close to the query location.

Quantitative results are reported in Table~\ref{tab:detector_dimension}, and representative reconstructions are shown in Fig.~\ref{fig:detector}. Across different numbers of projection views, the GRS-based interpolation generally improves reconstruction accuracy over conventional one-dimensional detector interpolation. The improvement indicates that measurements from nearby angular directions provide useful complementary information for estimating missing detector samples, supporting the local continuity induced by the proposed ray organization.

The visual results further show reduced streaking and improved structural recovery, particularly under sparse angular sampling. Some residual geometric artifacts can still be observed, suggesting that a fixed distance-weighted rule is insufficient to fully characterize the nonlinear variation of the projection field. Nevertheless, even such a simple interpolation strategy benefits from the local neighborhood structure of the \ourspaceab{}, motivating the learnable continuous modeling.

\def\arraystretch{1.1}
\renewcommand{\tabcolsep}{3 pt}{
\begin{table}
\caption{Comparison of detector-direction interpolation strategies under different numbers of projection views. All methods use the same FBP reconstruction after interpolation.}
\label{tab:detector_dimension}
\small
\begin{center}
\begin{tabular}{lccc}
\toprule[1pt]
Method & PSNR & NMSE & FSIM \\
\midrule
\multicolumn{4}{c}{30 views}\\
\midrule
1D Detector Interp. & 20.585$\pm$0.88 & 0.3041$\pm$0.045 & 0.6873$\pm$0.025 \\
\ourspaceab{} Neighbor Interp. & 21.103$\pm$0.87 & 0.2865$\pm$0.043 & 0.6868$\pm$0.024 \\
\midrule
\multicolumn{4}{c}{60 views}\\
\midrule
 1D Detector Interp. & 26.105$\pm$0.95 & 0.1612$\pm$0.025 & 0.7703$\pm$0.024 \\
\ourspaceab{} Neighbor Interp. & 26.739$\pm$0.91 & 0.1498$\pm$0.023 & 0.7790$\pm$0.018 \\
\midrule
\multicolumn{4}{c}{90 views}\\
\midrule
1D Detector Interp. & 30.143$\pm$1.03 & 0.1014$\pm$0.017 & 0.8566$\pm$0.019 \\
\ourspaceab{} Neighbor Interp. & 30.786$\pm$1.01 & 0.0941$\pm$0.015 & 0.8682$\pm$0.015 \\
\bottomrule[1pt]
\end{tabular}
\end{center}
\end{table}}

\renewcommand{\tabcolsep}{2 pt}{
\begin{figure}[t!]
	\begin{center}
		\begin{tabular}{cc}			
			 \includegraphics[width=0.48\linewidth]{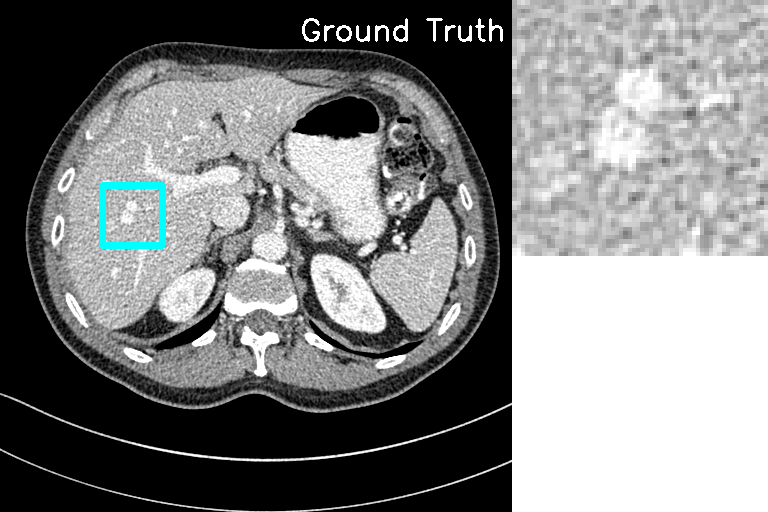}  & \includegraphics[width=0.48\linewidth]{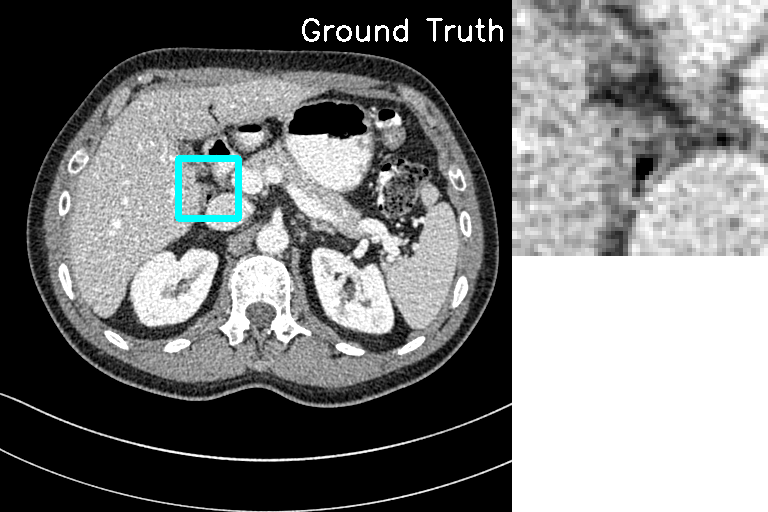}  \\
			\includegraphics[width=0.48\linewidth]{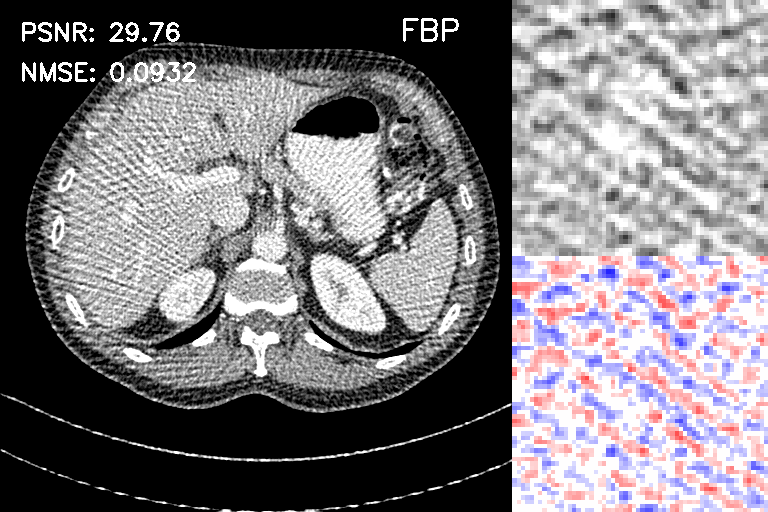}  & \includegraphics[width=0.48\linewidth]{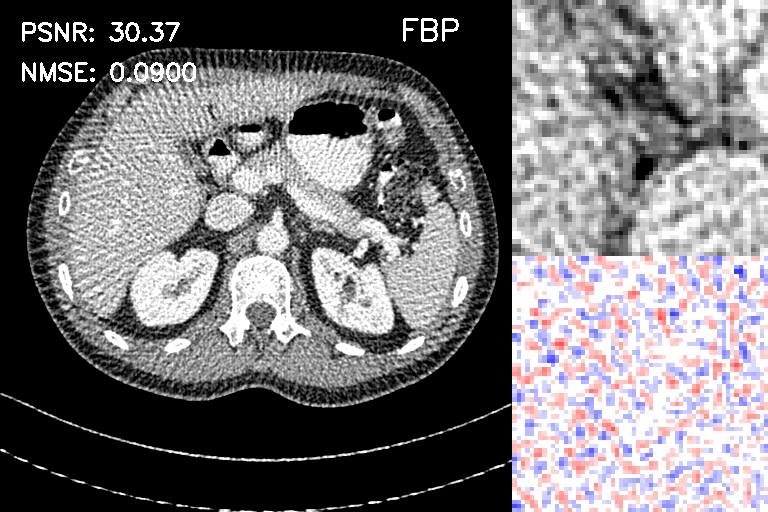}  \\
   
			\includegraphics[width=0.48\linewidth]{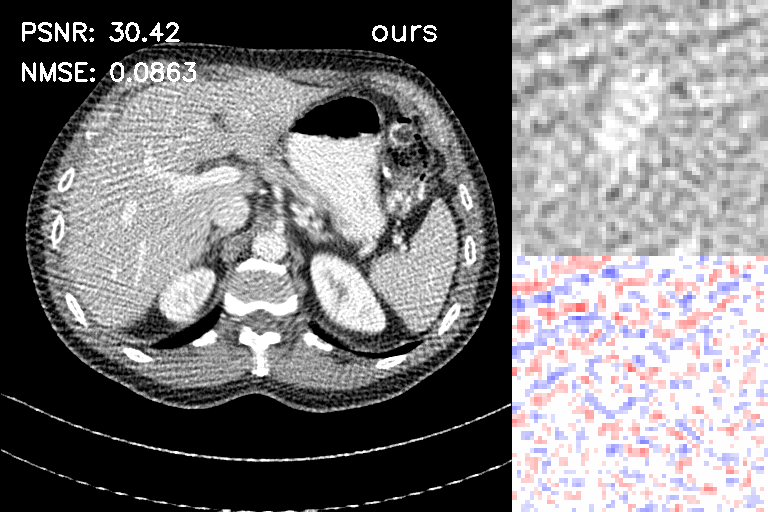}  & \includegraphics[width=0.48\linewidth]{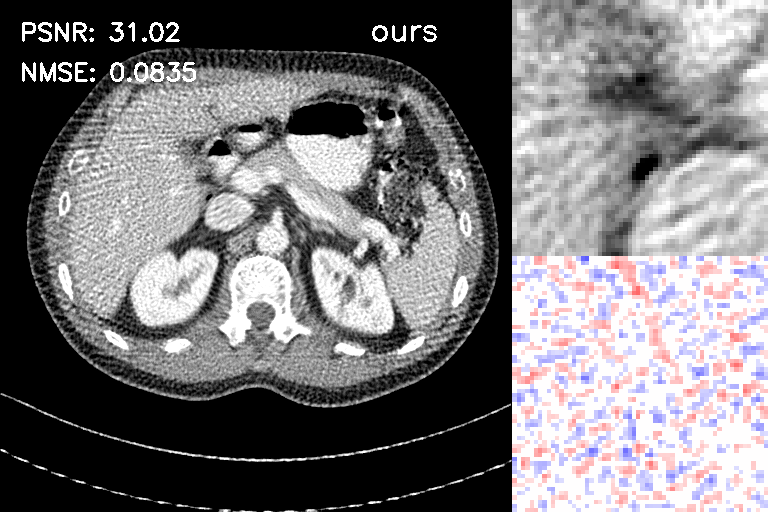}  \\

		\end{tabular}
		\caption{Visual comparison of detector-direction interpolation under the 90-view setting. Conventional interpolation estimates missing detector samples only from neighboring detector positions within the same view, whereas GRS-based interpolation additionally exploits geometrically neighboring rays from nearby views. All projection estimates are reconstructed using the same FBP procedure. Zoomed-in ROIs and error maps are indicated by the cyan boxes. The display window is $[-160,240]$ HU.}
		\label{fig:detector}
	\end{center}
\end{figure}}

\subsection{Interpolation along the View Dimension}\label{app:view_interpolation}

We next evaluate interpolation of missing projection views. Experiments use 30, 60, and 90 input views with angular upsampling factors of $\times2$, $\times3$, and $\times6$. Conventional view interpolation estimates an intermediate projection independently at each detector position using neighboring angular samples. Such an axis-wise strategy does not account for the fact that a small change in projection angle also changes the spatial relationship between the corresponding X-ray lines.

In the \ourspaceab{}, view interpolation is instead performed according to the local geometry of the rays. Measurements from nearby detector positions can therefore contribute to the estimation of an intermediate view when their corresponding X-ray paths are close to the target ray. This provides additional spatial context beyond conventional angle-only interpolation.

As reported in Table~\ref{tab:view_dimension}, the GRS-based strategy achieves improved reconstruction accuracy in most interpolation settings. The visual comparisons in Fig.~\ref{fig:view} further show that incorporating neighboring ray information helps preserve structural details and alleviates the rotational smoothing commonly introduced by one-dimensional angular interpolation. These results complement the detector-direction experiment and demonstrate that the two conventional sinogram dimensions provide mutually useful information once reorganized according to the underlying ray geometry.

\def\arraystretch{1.1}
\renewcommand{\tabcolsep}{6 pt}{
\begin{table*}
\caption{Comparison of view-direction interpolation strategies under different interpolation levels. All methods use the same FBP reconstruction after interpolation.}
\label{tab:view_dimension}
\small
\begin{center}
\begin{tabular}{cccccccc}
\toprule[1pt]
\multirow{2}*{\makecell{Original\\View}} & \multirow{2}*{\makecell{Interpolation\\Level}} & \multicolumn{3}{c}{1D Angular Linear Interpolation} & \multicolumn{3}{c}{\ourspaceab{} Neighbor Interpolation}\\
\cmidrule(r){3-5}  \cmidrule(r){6-8}
 &  & PSNR & NMSE & FSIM & PSNR & NMSE & FSIM\\
\midrule
\multirow{3}*{30} & $\times2$ & 24.170$\pm$0.85 & 0.2011$\pm$0.029 & 0.7558$\pm$0.028 & 24.582$\pm$0.86 & 0.1918$\pm$0.028 & 0.7664$\pm$0.027 \\
 & $\times3$ & 25.422$\pm$0.87 & 0.1741$\pm$0.025 & 0.8150$\pm$0.025 & 25.906$\pm$0.87 & 0.1647$\pm$0.024 & 0.8279$\pm$0.024 \\
 & $\times6$ & 26.275$\pm$0.83 & 0.1577$\pm$0.022 & 0.8670$\pm$0.016 & 26.532$\pm$0.85 & 0.1532$\pm$0.021 & 0.8621$\pm$0.017 \\
\midrule
\multirow{3}*{60} & $\times2$ & 29.747$\pm$0.98 & 0.1060$\pm$0.017 & 0.8950$\pm$0.019 & 30.116$\pm$0.96 & 0.1016$\pm$0.016 & 0.8989$\pm$0.018 \\
 & $\times3$ & 30.472$\pm$0.92 & 0.0974$\pm$0.014 & 0.9228$\pm$0.012 & 31.051$\pm$0.95 & 0.0912$\pm$0.014 & 0.9209$\pm$0.012 \\
 & $\times6$ & 30.607$\pm$0.90 & 0.0959$\pm$0.014 & 0.9254$\pm$0.011 & 31.080$\pm$0.94 & 0.0909$\pm$0.014 & 0.9237$\pm$0.011  \\
\midrule
\multirow{3}*{90} & $\times2$ & 33.784$\pm$0.95 & 0.0665$\pm$0.010 & 0.9581$\pm$0.008 & 33.785$\pm$0.95 & 0.0665$\pm$0.010 & 0.9580$\pm$0.008  \\
 & $\times3$ & 34.000$\pm$0.90 & 0.0649$\pm$0.009 & 0.9620$\pm$0.006 & 34.233$\pm$0.95 & 0.0632$\pm$0.010 & 0.9602$\pm$0.006 \\
 & $\times6$ & 33.922$\pm$0.90 & 0.0654$\pm$0.009 & 0.9617$\pm$0.006 & 34.514$\pm$0.96 & 0.0612$\pm$0.009 & 0.9577$\pm$0.008 \\
\bottomrule[1pt]
\end{tabular}
\end{center}
\end{table*}}

\renewcommand{\tabcolsep}{2 pt}{
\begin{figure}[t!]
	\begin{center}
		\begin{tabular}{cc}			
			\includegraphics[width=0.48\linewidth]{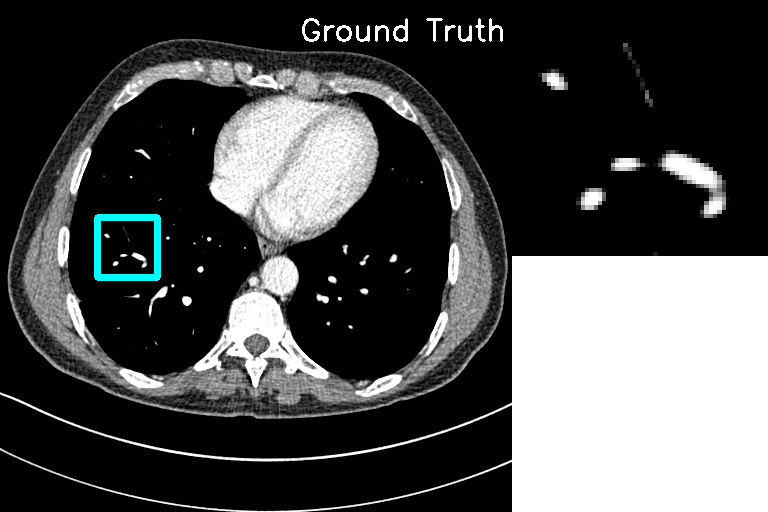}  & \includegraphics[width=0.48\linewidth]{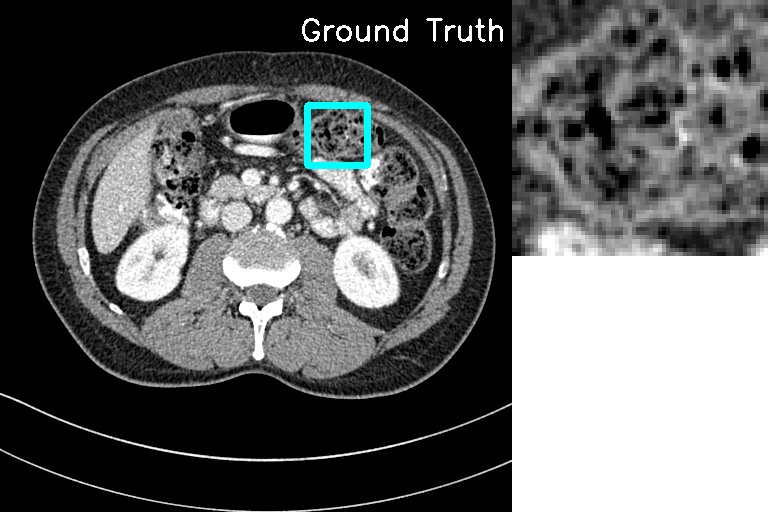}  \\
			
            \includegraphics[width=0.48\linewidth]{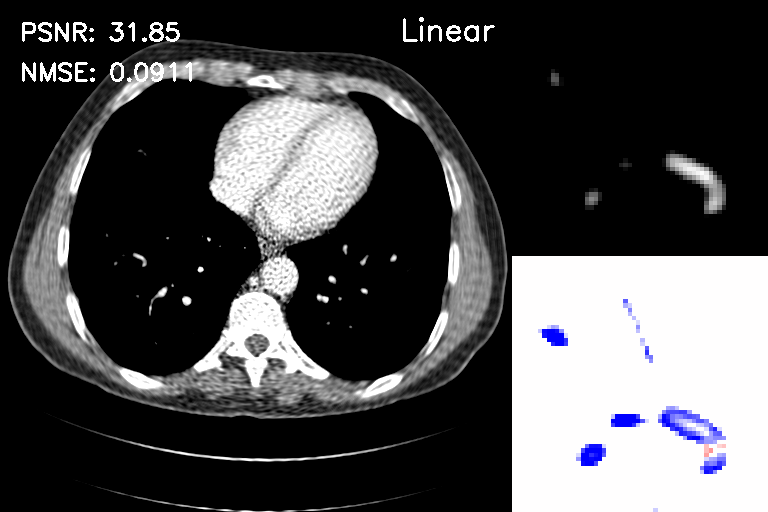}  & \includegraphics[width=0.48\linewidth]{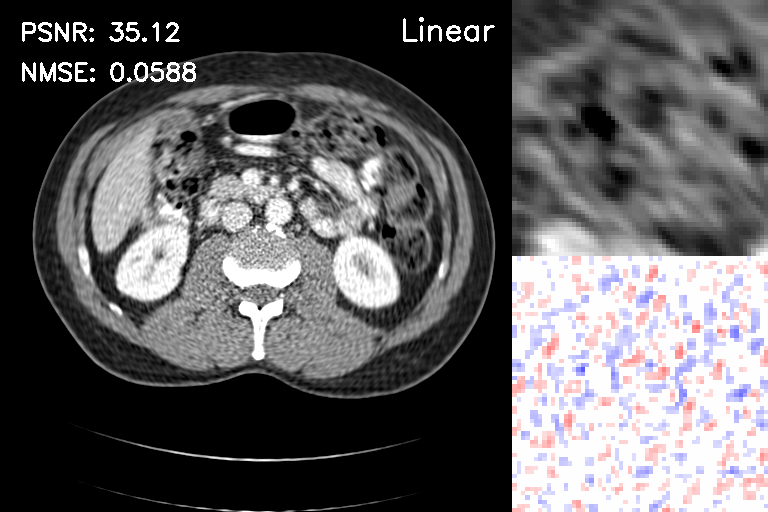}  \\
   
			\includegraphics[width=0.48\linewidth]{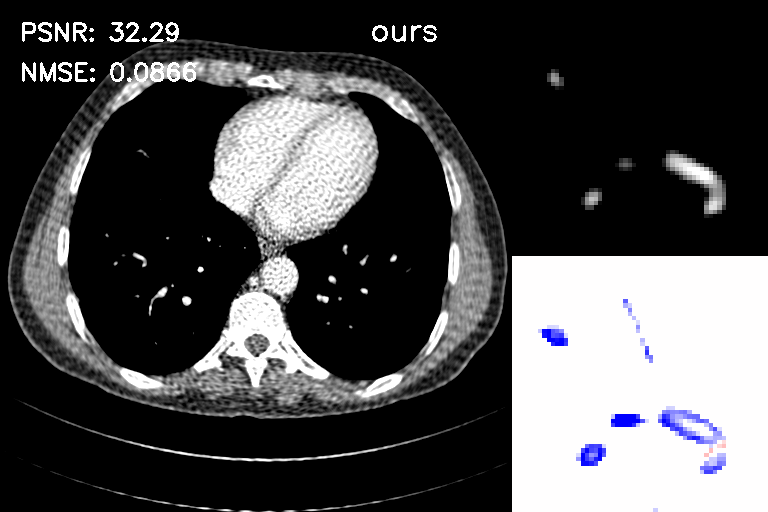}  & \includegraphics[width=0.48\linewidth]{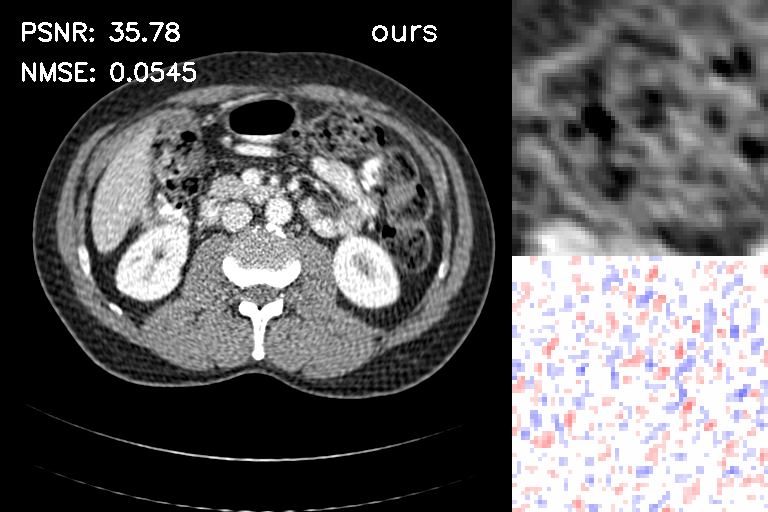}  \\

		\end{tabular}
		\caption{Visual comparison of view-direction interpolation under the 90-view setting. Conventional interpolation uses only neighboring angular samples at the same detector position, whereas GRS-based interpolation exploits neighboring X-ray rays jointly across angular and spatial-offset variations. All interpolated projections are reconstructed using the same FBP procedure. Zoomed-in ROIs and error maps are indicated by the cyan boxes. The display window is $[-160,240]$ HU.}
		\label{fig:view}
	\end{center}
\end{figure}}

\subsection{Discussion}
\label{app:interpolation_discussion}

The above experiments demonstrate that the \ourspaceab{} provides a more favorable local structure for projection interpolation than conventional axis-wise sinogram coordinates. Even with a simple fixed distance-weighted estimator, neighboring rays in the proposed space provide complementary information across both angular and spatial-offset variations, improving the estimation of missing detector samples and intermediate views.

At the same time, the remaining artifacts and the nonuniform improvements across different interpolation settings indicate that local projection variations cannot be fully described by a fixed distance-based weighting rule. These observations motivate learning the underlying continuous ray-integral field with a more expressive nonlinear model.

\section{Convergence Analysis}\label{sec:convergence}

\begin{figure}[htbp]
    \centering
    \includegraphics[width = 0.95\linewidth]{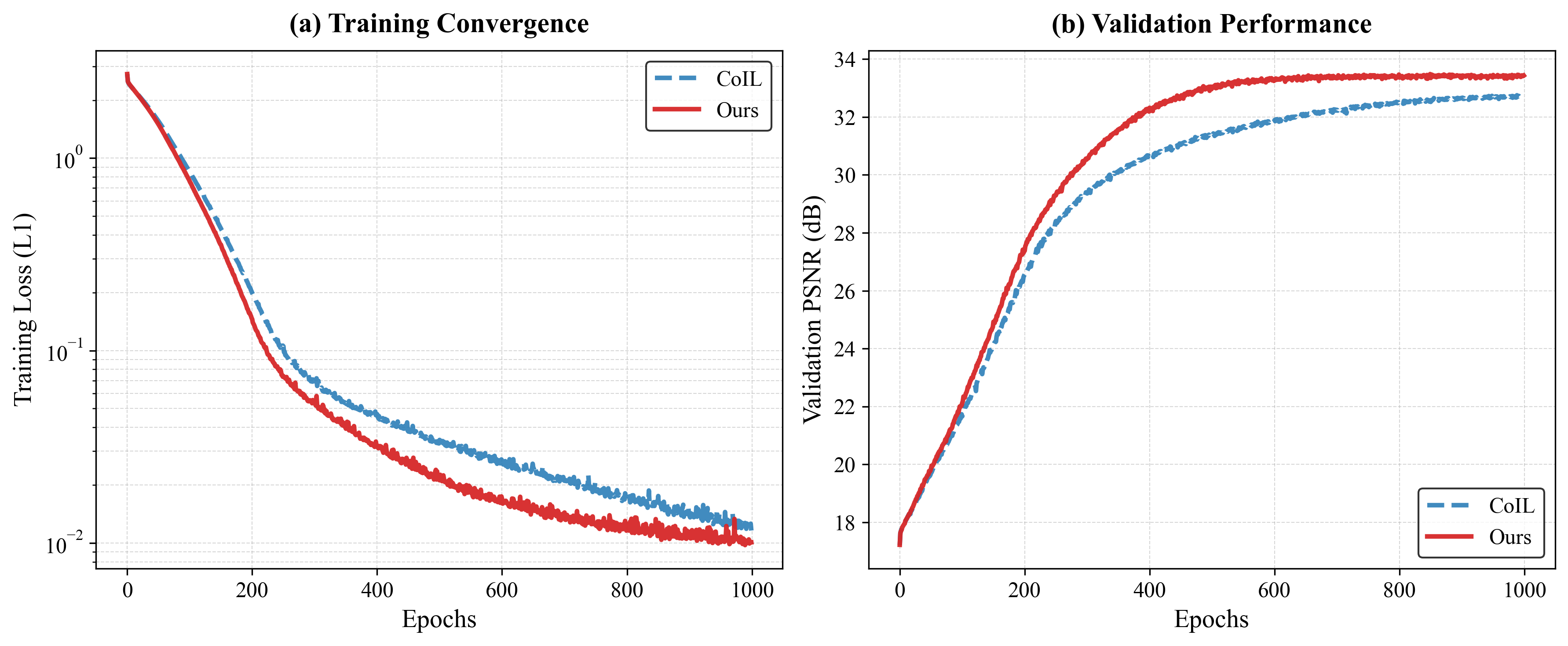}
    \caption{Convergence analysis of the INR optimization process comparing the baseline CoIL and our proposed \ourspaceab{}.}
    \label{fig:convergence}
\end{figure}

To further evaluate the efficiency and stability of the network optimization under different spatial representations, we track the evolution of the training loss and validation performance throughout the training process. For this analysis, we record the Mean Absolute Error (L1 Loss) computed directly on the measured sinogram, and the validation PSNR of the reconstructed images at each epoch. The comparative convergence curves for the baseline CoIL and our proposed \ourspaceab{} are presented in Fig.~\ref{fig:convergence}.

As depicted in the training loss curve (Fig.~\ref{fig:convergence} (a)), the baseline CoIL exhibits a slower convergence rate, which suggests that the inherent discontinuities within the conventional sinogram domain hinder the MLP from capturing high-frequency projection variations. In contrast, our proposed \ourspaceab{} dramatically accelerates the optimization process. The training loss drops rapidly in the early epochs and ultimately converges to a much lower residual error. This empirically validates that our manifold provides a smooth continuous space, perfectly aligning with the inductive bias of coordinate-based neural networks and making the underlying representation much easier to learn.

As shown in the validation PSNR curve (Fig.~\ref{fig:convergence}(b)), CoIL w/ \ourspaceab{} rapidly climbs to a high-quality regime, surpassing the baseline's final performance within just the first few hundred epochs. This confirms that our unified representation not only achieves a higher reconstruction quality but also requires significantly fewer iterations to reach diagnostic quality, substantially improving the overall computational efficiency of the INR pipeline.

\end{document}